\documentclass[10pt,final]{ieeeconf}

\AtBeginEnvironment{thebibliography}{\linespread{0.96}}

\DeclareRobustCommand{\AuthorMail}[2]{\href{mailto:#2}{#1}}
\addauthor{\AuthorMail{Yihang Zou}{ft_yhzou@mail.scut.edu.cn}}{1,equal}
\addauthor{\AuthorMail{Junpeng Tan}{tanjunpeng@westlake.edu.cn}}{2,equal}
\addauthor{\AuthorMail{Chunmei Qing}{qchm@scut.edu.cn}}{1,corresponding}
\addauthor{\AuthorMail{Ruixi Liang}{202464870791@mail.scut.edu.cn}}{1}
\addauthor{\AuthorMail{Haichuan Wei}{ft_haichuan.ve@mail.scut.edu.cn}}{1}
\authorbreak
\addauthor{\AuthorMail{Yi He}{202464870121@mail.scut.edu.cn}}{1}
\addauthor{\AuthorMail{Gao Wu}{202521012912@mail.scut.edu.cn}}{1}
\addauthor{\AuthorMail{Wanxiang Luo}{25B965023@stu.hit.edu.cn}}{3}
\addauthor{\AuthorMail{Haodong Li}{mickyhimself4@gmail.com}}{4}
\addauthor{\AuthorMail{Xiangmin Xu}{xmxu@scut.edu.cn}}{1}
\addauthor{\AuthorMail{Yefeng Zheng}{zhengyefeng@westlake.edu.cn}}{2}

\addaffiliation{1}{South China University of Technology, China}
\addaffiliation{2}{Westlake University, China}
\affiliationbreak
\addaffiliation{3}{Harbin Institute of Technology, China}
\addaffiliation{4}{The Chinese University of Hong Kong, Hong Kong SAR}
\addaffiliationbreak{equal}{\noexpand\textdagger}{These authors contributed equally.}
\addaffiliation{corresponding}{*}{Corresponding author: Chunmei Qing
  (\href{mailto:qchm@scut.edu.cn}{\texttt{qchm@scut.edu.cn}})}

\makeatletter
\renewcommand{\ieeeconf@printtitleblock}{%
  \if@twocolumn
    \ieeeconf@printauthors
    \smallskip
    {\let\large\small\ieeeconf@printaffiliations}%
  \fi
}
\makeatother

\AtEndEnvironment{abstract}{%
  \par\noindent\textit{Code and models:}
  \href{https://github.com/purpyviolet/MontageBridge}{github.com/purpyviolet/MontageBridge}%
}

\AtBeginDocument{\pagestyle{plain}}
\AddToHook{cmd/maketitle/after}{\thispagestyle{plain}}

\makeatletter
\let\ReviewMakeTitle\maketitle
\let\ReviewTitleBlock\ieeeconf@@maketitle
\makeatother
\usepackage[T1]{fontenc}
\usepackage{amsmath,amssymb,bm}
\usepackage{booktabs}
\usepackage{graphicx}
\usepackage{xcolor}
\usepackage{microtype}
\makeatletter
\ifieeeconf@doubleanonymous
  \newcommand{\icmebyline}{Anonymous ICME Submission}
  \patchcmd{\ieeeconf@printanonymousauthors}{Anonymous submission}{\icmebyline}
    {}{\ClassError{ieeeconf}{Could not set the ICME review byline}{}}
  \AtBeginDocument{\hypersetup{pdfauthor={\icmebyline}}}
\fi
\makeatother
\newcommand{\R}{\mathbb{R}}

\newcommand{\diag}{\operatorname{diag}}
\newcommand{\norm}[1]{\left\lVert #1\right\rVert}

\definecolor{matchteal}{HTML}{006D72}
\title{MontageBridge: Test-Time Neural Response Harmonization for Cross-Dataset EEG-to-Image Retrieval}

\makeatletter
\apptocmd{\ieeeconf@@maketitle}{%
  \begin{minipage}{\textwidth}
    \centering
    \includegraphics[width=\linewidth]{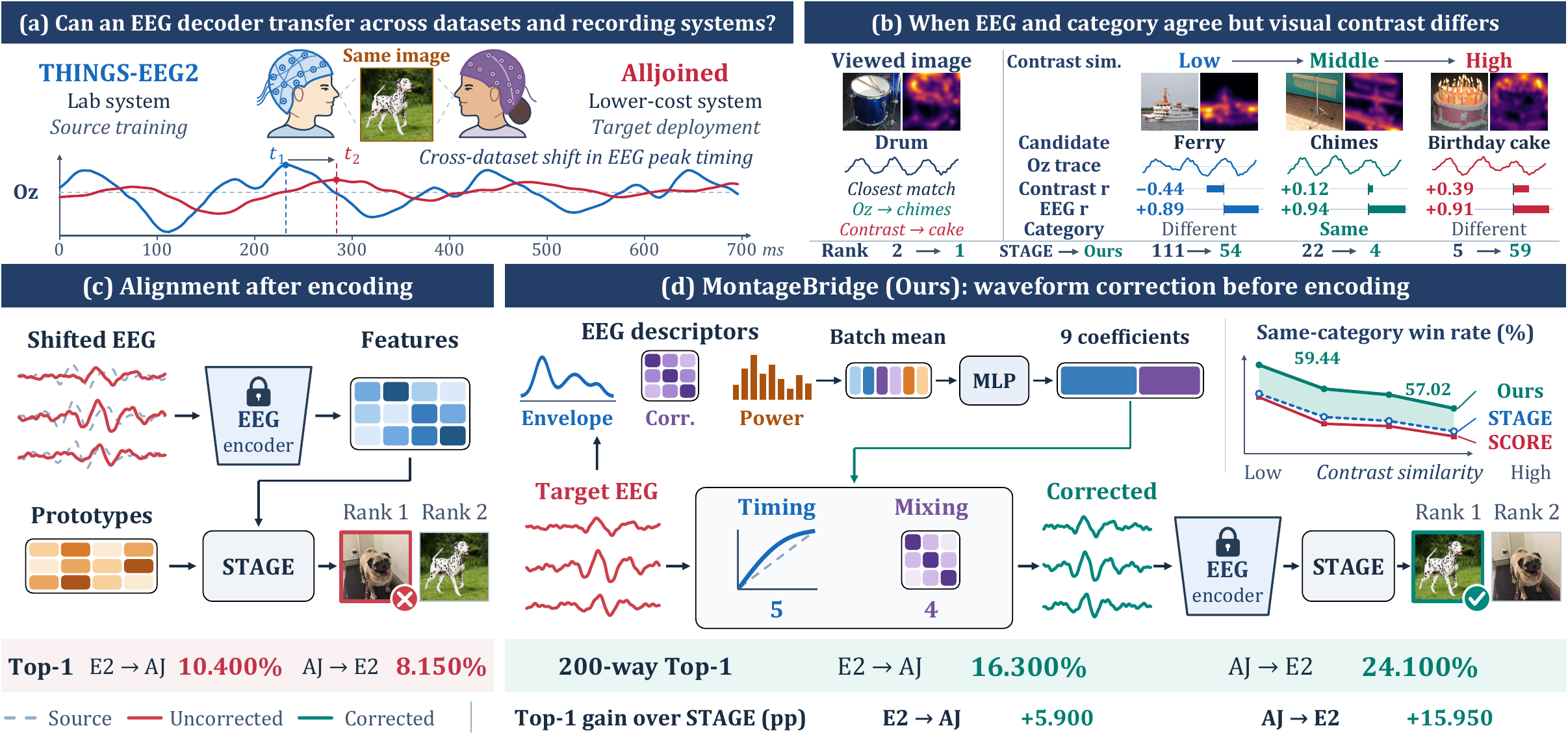}
    \def\@captype{figure}
    \caption{\textbf{Preserving semantic discriminability in cross-dataset EEG decoding.}
    (a) For the same image, the mean Oz response peaks at $t_1$ in THINGS-EEG2~\cite{gifford2022things} and $t_2$ in Alljoined~\cite{xu2025alljoined}.
    (b) Among the three alternatives, the birthday cake most closely matches the drum's local contrast pattern. The chimes share its category and elicit the most similar Oz response. STAGE ranks the cake above the chimes, whereas MontageBridge reverses their order and ranks the drum first.
    (c) STAGE~\cite{stage} aligns features after encoding.
    (d) MontageBridge corrects waveforms before the frozen encoder and STAGE readout. The inset shows how often a same-category image outranks an unrelated distractor as the distractor's contrast similarity to the viewed image increases.}
    \label{fig:teaser}
  \end{minipage}\par
  \vskip 1.0\baselineskip
}{}{\ClassError{paper}{Could not attach the first-page teaser}{}}
\makeatother

\begin{document}

\maketitle
\begin{abstract}
\noindent Differences across participants and electroencephalography (EEG) systems induce substantial cross-dataset distribution shifts, hindering EEG-to-image retrieval. The challenge is to reduce domain shifts shared across stimuli while retaining the neural cues that distinguish semantically related images from visually similar distractors.
To address these challenges, we propose MontageBridge, a test-time neural response harmonization framework for cross-dataset EEG-to-image retrieval. Its plug-and-play waveform corrector estimates batch-shared temporal and channel-mixing coefficients from unlabeled target EEG to mitigate domain shifts before encoding. To preserve semantic discriminability, we introduce cross-image shared perturbation learning, which estimates corrections and supervises retrieval on disjoint image sets subjected to identical perturbations. This encourages the correction of shared domain shifts while preserving stimulus-specific neural representations, enabling test-time adaptation without parameter updates.
Combined with statistical STAGE, MontageBridge improves 200-way Top-1 retrieval accuracy from 10.40\% to 16.30\% on THINGS-EEG2 $\to$ Alljoined and from 8.15\% to 24.10\% in the reverse direction using pooled queries. Top-5 accuracy rises from 25.83\% to 36.15\% and from 27.00\% to 52.45\%, respectively.
\end{abstract}
\section{Introduction}
\label{sec:introduction}

Given a brain response recorded with electroencephalography (EEG), EEG-to-image retrieval aims to identify the viewed image. Existing methods typically require thousands of EEG-image pairs per participant~\cite{gifford2022things,song2024nice}. Transferring a decoder across datasets would reduce this burden, particularly for users of lower-cost systems~\cite{xu2025alljoined}. Yet responses to the same image can differ substantially across participants and acquisition systems.
\begin{figure*}[t]
\centering
\includegraphics[width=\textwidth]{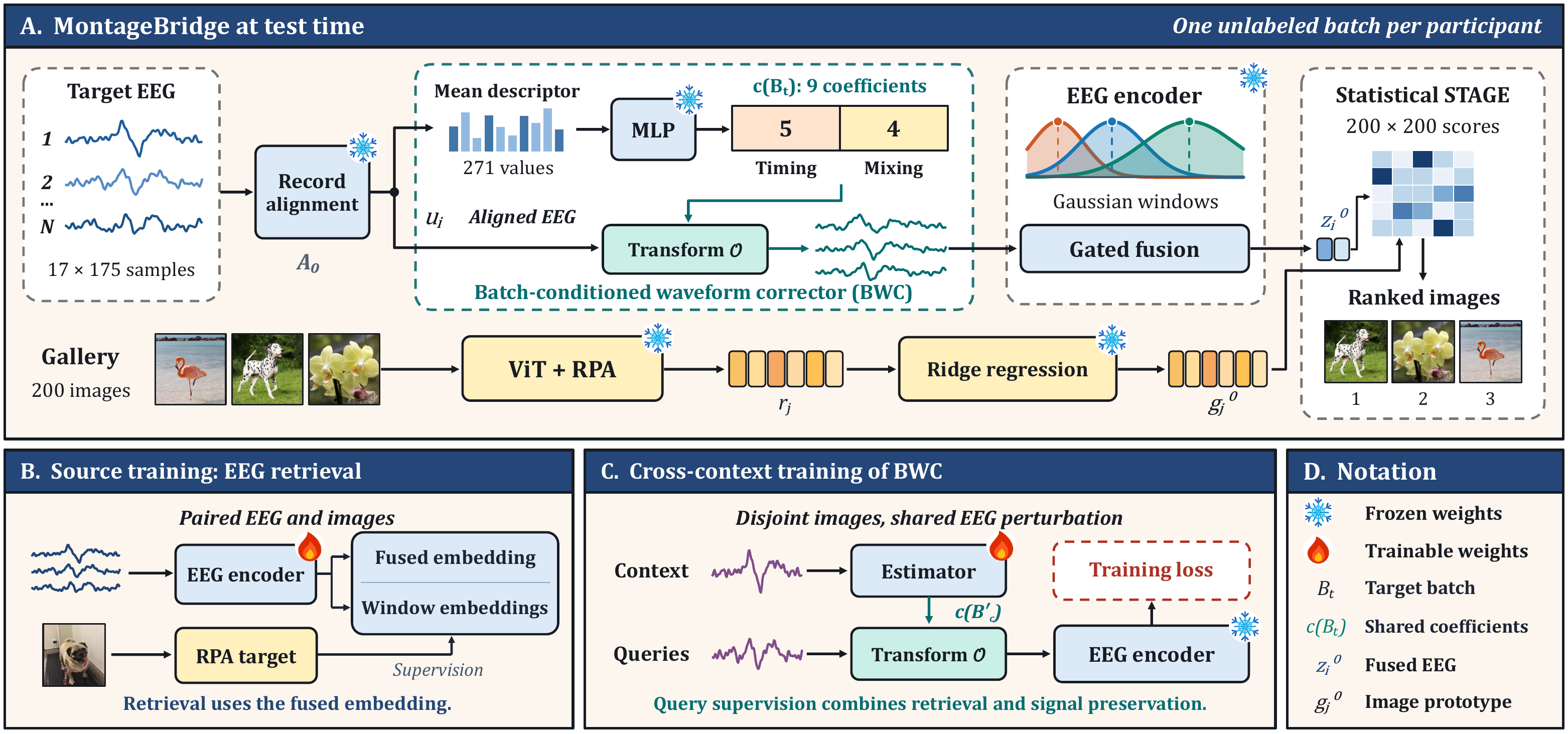}
\caption{MontageBridge. (A) BWC estimates $c(B_t)$ once and corrects each aligned record $u_i$ separately before encoding. (B) Source images supervise fused and per-window embeddings. (C) The estimator learns to correct queries from a perturbed context $B_c'$ with disjoint images. (D) Symbols and trainable parameters. Waveforms and scores are schematic.}
\label{fig:architecture}
\end{figure*}

Despite advances in visual representations~\cite{liu2026vieeg,jin2026rpa} and EEG--image alignment~\cite{li2025neuralmcrl,li2025realmind}, EEG responses vary across sessions~\cite{ma2022session} and participants~\cite{jiang2026samga}. In Fig.~\ref{fig:teaser}(a), the same image elicits peaks at different times across datasets. In Fig.~\ref{fig:teaser}(b), statistical STAGE~\cite{stage} ranks a cake above chimes for a viewed drum. The cake resembles the drum in local contrast, whereas the chimes share its category and elicit a more similar Oz response. STAGE aligns features after encoding (Fig.~\ref{fig:teaser}(c)). Correcting the waveform before encoding reverses the ranking (Fig.~\ref{fig:teaser}(d)).

To quantify this phenomenon, we exclude exact matches and compare same-category candidates against unrelated distractors with varying local-contrast similarity. For all 30 participants, SCORE~\cite{cui2026score} and statistical STAGE exhibit lower same-category win rates against high-similarity distractors (Fig.~\ref{fig:teaser}(d)). Existing test-time methods mitigate domain shifts via feature calibration~\cite{schneider2020covariate,huang2026sattc,cui2026score}, encoder adaptation~\cite{chen2026hstta}, or joint matching~\cite{stage}.
When a response peak shifts across pooling windows, the encoder assigns it different weights. A matcher sees the pooled features but has no direct access to the original peak time.
While EEG alignment facilitates cross-subject transfer~\cite{he2020alignment} and cross-dataset P300 classification~\cite{song2024p300}, and SENSA~\cite{zou2026sensa} separates shared from image-specific neural activity, EEG-to-image retrieval requires correcting shared domain shifts while preserving stimulus-specific semantic information.

We propose MontageBridge, a framework for test-time neural response harmonization (Fig.~\ref{fig:teaser}(d)). To mitigate domain shifts before encoding loses temporal information, we introduce a plug-and-play batch-conditioned waveform corrector (BWC) that calibrates response timing and channel mixing. Motivated by the observation that domain-specific distortions are shared across responses to different images, we further introduce cross-context training, applying identical perturbations to two disjoint image sets while decoupling correction estimation from retrieval supervision. This encourages stimulus-independent domain correction while preserving semantically discriminative neural representations.
Our contributions are:
\begin{itemize}
\item MontageBridge learns corrections that transfer across images, enabling a frozen EEG decoder to adapt to new recording systems without target labels.
\item BWC estimates a shared transform from batch statistics and applies it to each waveform separately before encoding.
Nine coefficients suffice to improve retrieval with both independent cosine ranking and joint matching.
\item MontageBridge improves 200-way Top-1 over statistical STAGE for 26 of 30 participants, gaining 5.90 points from THINGS-EEG2~\cite{gifford2022things} to Alljoined~\cite{xu2025alljoined} and 15.95 in reverse.
\end{itemize}
\section{Method}
\label{sec:method}

\subsection{Framework Overview}
\label{sec:overview}

At test time, MontageBridge corrects EEG before temporal pooling (Fig.~\ref{fig:architecture}(A)). We train the retriever (B), then freeze it to learn waveform correction (C). Panel (D) defines the symbols and marks trainable components. Given $N$ unlabeled records from one participant and $N$ candidate images, we align each record with $A_0$ and estimate shared coefficients $c(B_t)$ from the batch. The frozen encoder $E$ embeds each corrected record as $z_i^0$, and $G$ predicts an EEG prototype $g_j^0$ per image. The ranking is
\begin{equation}
\mathbf{R} = \mathcal{S}\left(
\left\{E\left(\mathcal{O}(A_0(x_i),c(B_t))\right)\right\}_{i=1}^{N},
\left\{G(I_j)\right\}_{j=1}^{N}
\right),
\end{equation}
where $\mathcal{O}$ denotes waveform correction and $\mathcal{S}$ 
denotes statistical STAGE~\cite{stage} for joint retrieval ranking. 

\subsection{Batch-conditioned Waveform Corrector}
\label{sec:correction}

Latency shifts across datasets~\cite{song2024p300} can move peaks between pooling windows. We therefore correct waveforms before encoding.
The source-trained $A_0$ predicts an affine time warp from each record's amplitude envelope, resamples the signal, centers each channel and normalizes by the record's root mean square.
Whereas $A_0$ operates on individual records, the batch-conditioned waveform corrector (BWC) estimates a common transform $\mathcal O$ from the aligned batch $B_t=\{u_i=A_0(x_i)\}_{i=1}^N$.

\noindent\textbf{Shared coefficients.} For $u_i\in\R^{C\times T}$, $\mathbf d(u_i)$ collects log channel powers, pairwise correlations, envelope samples and log-relative powers over time intervals and filter residuals.
Suppose
$\mathbf d(u_i)=\mu_s+\Delta_{\mathcal D}+b_p+\epsilon_i$,
with dataset and participant offsets $\Delta_{\mathcal D},b_p$ from the source mean $\mu_s$.
For independent zero-mean image residuals with covariance $\Sigma$, averaging $K$ descriptors retains both offsets while reducing residual covariance to $\Sigma/K$.
We standardize the descriptor mean $\bar{\mathbf d}_B$ of batch $B$ using source scales $\sigma_s$ and predict
\begin{equation}
 c(B)=\tanh f_\phi\!\left(\operatorname{clip}\!\left(
 \frac{\bar{\mathbf d}_B-\mu_s}{\sigma_s},-\kappa_d,\kappa_d\right)\right).
 \label{eq:context}
\end{equation}
The network $f_\phi$ maps 271 inputs through two 128-unit GELU layers to five timing and four mixing coefficients. We apply the same coefficients to each waveform separately.

\noindent\textbf{Temporal resampling.} A shift $c_s$, log-scale $c_r$ and local deformations $c_k$ set the input coordinate for $t=0,\ldots,T-1$:
\begin{align}
 \psi_c(t)&=(t-t_\star)\exp(\kappa_r c_r)+t_\star+\kappa_s c_s\nonumber\\
 &\quad+\kappa_w\sum_{k=1}^{K_{\rm warp}}\frac{c_k}{k}
   \sin\!\left(\frac{k\pi t}{T-1}\right).
 \label{eq:warp}
\end{align}
The translation spans $\pm10$ samples ($\pm40$\,ms). Dilation is centered
at sample $t_\star=87$, and three sine terms adjust timing locally.
Linear interpolation with reflected boundaries gives $\widetilde u(t)=u(\psi_c(t))$.

\noindent\textbf{Channel mixing.} We project the resampled signal onto four spatial directions $V$, weight the projections by $c_m$ and add them back along four other directions $U$:
\begin{equation}
 \mathcal O(u,c)=\widetilde u+\kappa_m U\diag(c_m)V^\top\widetilde u .
 \label{eq:response}
\end{equation}
Here $U,V\in\R^{17\times4}$ are disjoint blocks of a fixed orthonormal basis and $\kappa_m=0.12$.
Setting $c=0$ bypasses both corrections: $\mathcal O(u_i,0)=A_0(x_i)$.

\subsection{Training and Retrieval}

\noindent\textbf{Source Training for EEG Retrieval.}
\label{sec:rpa}
RPA~\cite{jin2026rpa} adapts visual patches to source EEG to yield image targets $r_j$ (Fig.~\ref{fig:architecture}(B)).
For three overlapping Gaussian windows $v\in\mathcal V=\{1,2,3\}$, we project EEG features $h_i^v$ jointly by gated concatenation and separately for auxiliary supervision. With learned gates $\alpha_i^v$ and $\nu(a)=a/\norm{a}_2$,
\begin{equation}
 z_i^0=\nu\!\left(P_0([\alpha_i^v h_i^v]_{v\in\mathcal V})\right),
 \quad z_i^v=\nu(P_v(h_i^v)).
 \label{eq:fusion}
\end{equation}
Each view ranks images by cosine similarity to $r_j$. To retain shared stimulus cues, we align each augmented window embedding to another participant's clean counterpart for the same image by cosine distance.
With $E$ frozen, $G$ predicts each image's mean EEG embedding across source participants~\cite{zuo2026chorus} by centered ridge regression:
\begin{equation}
 g_j^v=\nu(W_v r_j+b_v),\qquad v\in\{0\}\cup\mathcal V.
 \label{eq:prototypes}
\end{equation}

\noindent\textbf{Cross-Context Training.}
We freeze the retriever and train $f_\phi$ (Fig.~\ref{fig:architecture}(C)).
Context $B_c$ and queries $B_q$ contain disjoint images from one source participant after $A_0$. Both share a 41-parameter perturbation $D_\delta$ of timing, gains, mixing, and filter responses (identity with probability $0.1$):
\begin{equation}
\begin{aligned}
 B_c' &= \{D_\delta(u):u\in B_c\},\\
 \widehat u &= \mathcal O\big(D_\delta(u),c(B_c')\big),\quad u\in B_q .
\end{aligned}
\label{eq:episode}
\end{equation}
The two sets share the distortion but differ in visual content, so query supervision rewards corrections that transfer across images.
For image discrimination, we compute cross-entropy over source prototypes at temperature $0.07$, weighting the fused loss $\mathcal L_{\rm global}$ by $1$ and the mean window loss $\mathcal L_{\rm phase}$ by $0.1$.
To preserve the clean response, we compare $\widehat u$ with $u$ by mean cosine distance across views ($\mathcal L_{\rm retain}$, $0.5$) and waveform mean squared error ($\mathcal L_{\rm signal}$, $0.2$).
On clean inputs, $\mathcal L_{\rm identity}$ penalizes mean squared waveform changes with weight $0.02$.
To limit correction strength, $\mathcal L_{\rm code}$ penalizes the squared code norm divided by 41 with weight $0.001$.

\noindent\textbf{Retrieval with a Frozen Encoder.}
With network weights fixed, we reset statistics per participant.
Statistical STAGE~\cite{stage} aligns fused EEG embeddings to 
image prototypes via moment matching and soft Procrustes, 
and computes an entropy-regularized transport plan~\cite{cuturi2013sinkhorn}:
\begin{equation}
P^{*} = \arg\max_{P\in\mathcal{U}_N}
\langle P,S\rangle+\varepsilon H(P),
\end{equation}
where $S_{ij}=\mathrm{sim}(\tilde{z}_i^0,g_j^0)$ denotes
the aligned similarity, $H(P)$ is the transport entropy, 
and $\mathcal{U}_N=\{P\geq0:P\mathbf{1}=P^\top\mathbf{1}
=\frac{1}{N}\mathbf{1}\}$ imposes uniform marginals.
Candidate images are ranked by the transport mass $P_{ij}^{*}$.
\section{Experiments}
\label{sec:experiments}

\begin{table}[!t]
\centering
\caption{Bidirectional 200-way retrieval (\%). SAW is the whitening step of SATTC~\cite{huang2026sattc}. Bold marks the best score per column.}
\label{tab:main}
\small
\setlength{\tabcolsep}{3pt}
\begin{tabular*}{\columnwidth}{@{\extracolsep{\fill}}lrrrr@{}}
\toprule
& \multicolumn{2}{c}{E2 $\to$ AJ}
& \multicolumn{2}{c}{AJ $\to$ E2}\\
\cmidrule(lr){2-3}\cmidrule(lr){4-5}
Method & Top-1 & Top-5 & Top-1 & Top-5\\
\midrule
\multicolumn{5}{@{}l}{\textit{Source-only retrieval}}\\
Visual cosine~\cite{jin2026rpa} & 4.20 & 14.28 & 2.05 & 10.15\\
Prototype cosine, Sec.~\ref{sec:rpa} & 4.30 & 15.18 & 1.75 & 9.20\\
\midrule
\multicolumn{5}{@{}l}{\textit{Feature calibration and matching without gradients}}\\
CSLS~\cite{lample2018word} & 6.15 & 18.73 & 2.60 & 11.45\\
Moment matching~\cite{cui2026score} & 7.45 & 20.38 & 4.10 & 15.20\\
T3A~\cite{iwasawa2021t3a} & 4.40 & 10.23 & 1.75 & 5.20\\
LAME~\cite{boudiaf2022lame} & 0.50 & 13.78 & 0.50 & 8.15\\
SAW~\cite{huang2026sattc} & 7.18 & 19.53 & 3.40 & 12.50\\
SATTC~\cite{huang2026sattc} & 6.85 & 19.28 & 3.30 & 12.10\\
SCORE~\cite{cui2026score} & 9.73 & 24.48 & 6.40 & 20.90\\
CHORUS~\cite{zuo2026chorus} & 9.73 & 24.63 & 10.55 & 31.60\\
STAGE~\cite{stage} & 10.40 & 25.83 & 8.15 & 27.00\\
\midrule
\multicolumn{5}{@{}l}{\textit{Feature adapter updates}}\\
Tent~\cite{wang2021tent} & 7.68 & 21.05 & 3.50 & 14.65\\
SHOT~\cite{liang2020shot} & 7.58 & 21.30 & 4.00 & 14.70\\
STAGE~\cite{stage} & 9.90 & 25.18 & 8.05 & 26.40\\
\midrule
\multicolumn{5}{@{}l}{\textit{Low-rank EEG encoder and normalization updates}}\\
Global alignment~\cite{chen2026hstta} & 10.35 & 26.95 & 4.60 & 16.75\\
Tent~\cite{wang2021tent} & 8.23 & 23.15 & 0.95 & 5.05\\
SHOT~\cite{liang2020shot} & 10.85 & 26.45 & 10.45 & 25.75\\
Soft contrastive~\cite{lafon2025cliptta} & 11.15 & 27.03 & 9.50 & 29.00\\
HSTTA~\cite{chen2026hstta} & 10.35 & 26.95 & 7.85 & 25.45\\
\midrule
\textbf{MontageBridge} & \textbf{16.30} & \textbf{36.15} & \textbf{24.10} & \textbf{52.45}\\
\bottomrule
\end{tabular*}
\end{table}

\subsection{Experimental Setup}
\noindent\textbf{Data and Transfer Protocol:}
All participants in THINGS-EEG2 (E2, $n=10$) and Alljoined
(AJ, $n=20$) viewed the same 16,540 training and 200 test images,
with no overlap between sets. We train on all 16,540 images per
source participant. We use 17 shared
posterior electrodes and $[0,0.7)$\,s at 250\,Hz. AJ uses common-average
referencing, baseline correction and fixed resampling.
For each target participant, we reset adaptation and average trials
across sessions per test image. We jointly match that person's 200
unlabeled EEG queries to the full 200-image gallery without target
training data or query--image pairings.

\noindent\textbf{Training and Comparisons:}
We train the visual adapter, EEG encoder and BWC for 25, 40 and
6 epochs, respectively. Visual cosine and CHORUS rank visual
embeddings $r_j$; other methods rank predicted EEG
prototypes $g_j^0$ (Table~S1). We refit STAGE per condition.
Feature adaptation updates a normalization head or STAGE adapter
for 40 steps. Encoder adaptation tunes rank-16 adapters and
normalization; HSTTA uses four session means (Table~S2).

\noindent\textbf{Metrics and Uncertainty:}
We average Top-1 and Top-5 over participants (chance: 0.5\% and
2.5\%). We use 50,000 paired participant bootstrap draws for pointwise
95\% percentile intervals, fixing the source model and gallery.

\subsection{Retrieval under Heterogeneous Acquisition}

With statistical STAGE, BWC raises Top-1 by 5.90 points on AJ
($[3.40,8.80]$) and 15.95 on E2 ($[13.15,18.75]$), helping 16 of 20
and all ten participants, respectively (Table~\ref{tab:main}).
Both metrics improve across all three seed pairs, with Top-1 gains of
$5.53\pm0.42$ and $14.68\pm1.23$ points (mean $\pm$ SD; Table~S4).

BWC adds 2.58 and 1.05 Top-1 points with cosine ranking.
Its gains are 3.33 and 14.90 points larger with STAGE on the
same embeddings (Table~S7). Cosine scores each query separately.
STAGE also uses the corrected queries to estimate a common
alignment, so each waveform can influence the entire batch.

\begin{figure}[t]
\centering
\begingroup
\definecolor{gridnavy}{HTML}{223F68}
\definecolor{gridlight}{HTML}{EAF0F6}
\definecolor{gridhit}{HTML}{CB342F}
\setlength{\fboxsep}{0pt}
\setlength{\fboxrule}{1.15pt}
\fontsize{7.5}{8.5}\selectfont
\newcommand{\panelwidth}{\dimexpr(\columnwidth-46pt)/2\relax}
\newcommand{\tilewidth}{\dimexpr(\panelwidth-27pt)/3\relax}
\newcommand{\gridcell}[3]{%
  \vbox to #2{\vfil\hbox to #1{\hfil\strut #3\hfil}\vfil}}
\newcommand{\gridhead}[1]{%
  \vbox{\offinterlineskip
    \hbox{\colorbox{gridnavy}{\gridcell{\panelwidth}{14pt}{\color{white}\bfseries #1}}}%
    \hbox{\colorbox{gridlight}{\color{gridnavy}\fontsize{7}{8}\selectfont
      \gridcell{\tilewidth}{12pt}{Top-1}\kern1pt
      \gridcell{\tilewidth}{12pt}{Top-2}\kern1pt
      \gridcell{\tilewidth}{12pt}{Top-3}\kern1pt
      \gridcell{24pt}{12pt}{\bfseries Rank}}}}}
\newcommand{\gridmatch}{\raisebox{\fboxrule}{\fcolorbox{gridhit}{white}{%
  \includegraphics[width=\dimexpr\tilewidth-2\fboxrule\relax]{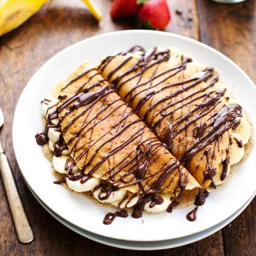}}}}
\newcommand{\gridrow}[1]{%
  \colorbox{gridlight}{\gridcell{40pt}{\tilewidth}{%
    \color{gridnavy}\fontsize{6.8}{8}\selectfont #1}}\kern1pt}
\newcommand{\gridresults}[4]{%
  #1\kern1pt#2\kern1pt#3\kern1pt
  \colorbox{gridlight}{\gridcell{24pt}{\tilewidth}{\bfseries
    \ifnum#4<4\color{gridhit}\else\color{gridnavy}\fi #4}}}
\vbox{\offinterlineskip
  \hbox{%
    \colorbox{gridnavy}{\gridcell{14pt}{26pt}{\bfseries\color{white}GT}}%
    \includegraphics[width=26pt]{figures/retrieval/054_crepe_18s.png}\kern1pt
    \gridhead{EEG2 $\to$ Alljoined}\kern5pt\gridhead{Alljoined $\to$ EEG2}}%
  \kern1pt
  \hbox{\gridrow{Source-only}%
    \gridresults{{\includegraphics[width=\tilewidth]{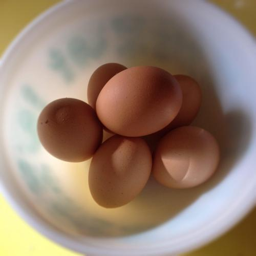}}}{\includegraphics[width=\tilewidth]{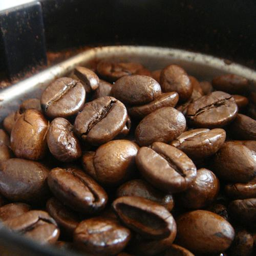}}{{\includegraphics[width=\tilewidth]{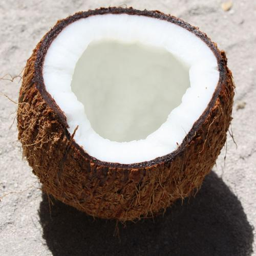}}}{105}\kern5pt
    \gridresults{{\includegraphics[width=\tilewidth]{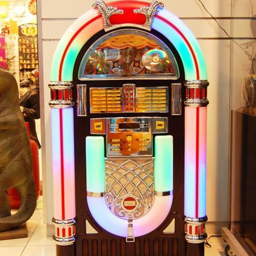}}}{\includegraphics[width=\tilewidth]{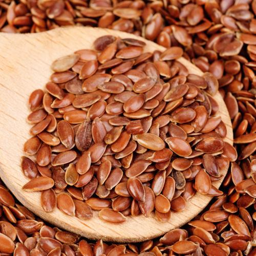}}{{\includegraphics[width=\tilewidth]{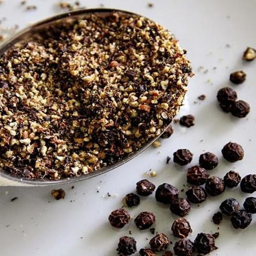}}}{5}}%
  \kern1pt
  \hbox{\gridrow{STAGE}%
    \gridresults{{\includegraphics[width=\tilewidth]{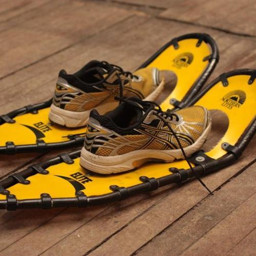}}}{\includegraphics[width=\tilewidth]{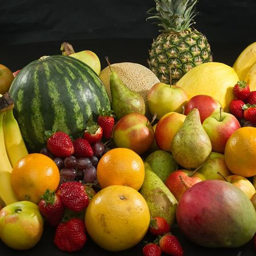}}{{\includegraphics[width=\tilewidth]{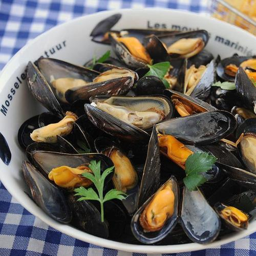}}}{15}\kern5pt
    \gridresults{{\includegraphics[width=\tilewidth]{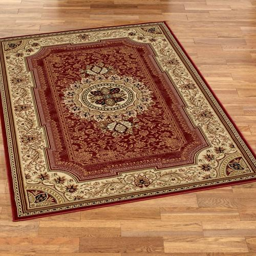}}}{\includegraphics[width=\tilewidth]{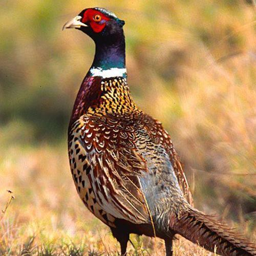}}{{\includegraphics[width=\tilewidth]{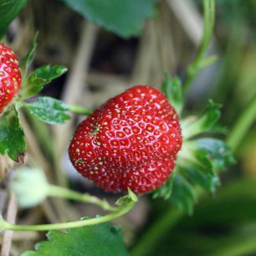}}}{41}}%
  \kern1pt
  \hbox{\gridrow{\bfseries Ours}%
    \gridresults{\gridmatch}{\includegraphics[width=\tilewidth]{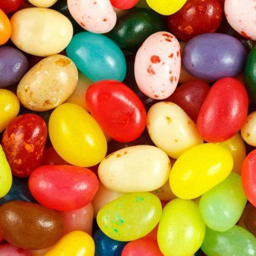}}{{\includegraphics[width=\tilewidth]{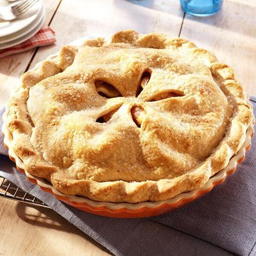}}}{1}\kern5pt
    \gridresults{\gridmatch}{\includegraphics[width=\tilewidth]{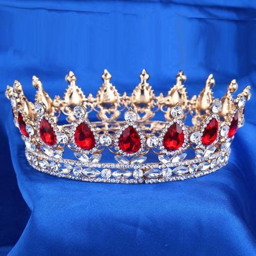}}{{\includegraphics[width=\tilewidth]{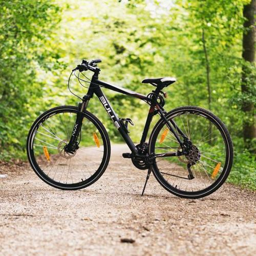}}}{1}}}
\endgroup
\caption{For participant 01, query 54 (zero-based) is the first to
rise from outside STAGE's top five to first in both directions.
Red marks the target. Source-only uses prototype cosine. See Figs.~S1--S2.}
\label{fig:retrieval}
\end{figure}

In Fig.~\ref{fig:retrieval}, BWC raises the crepe from 15th on AJ and
41st on E2 to first on both. It corrects 413 Top-1 errors on AJ and
390 on E2 while introducing 177 and 71, respectively. Over half the
new hits (212 and 225) were outside STAGE's top five, so BWC does
more than reorder a shortlist.

\subsection{Ablation Study: Learning a Shared Correction}

\begin{table}[!t]
\centering
\small
\caption{Source-retrained ablations with statistical STAGE~\cite{stage} (\%).}
\label{tab:components}
\setlength{\tabcolsep}{2pt}
\begin{tabular*}{\columnwidth}{@{\extracolsep{\fill}}lrrrr@{}}
\toprule
& \multicolumn{2}{c}{E2 $\to$ AJ} & \multicolumn{2}{c}{AJ $\to$ E2}\\
\cmidrule(lr){2-3}\cmidrule(lr){4-5}
Correction & Top-1 & Top-5 & Top-1 & Top-5\\
\midrule
No batch time warp & 10.08 & 25.63 & 7.75 & 26.45\\
Constant correction & 10.50 & 25.98 & 8.15 & 25.05\\
Timing only & 16.00 & 36.18 & 23.45 & 52.80\\
\midrule
Independent $\delta$ per record & 9.03 & 24.48 & 18.00 & 45.55\\
Independent $\delta$ per set & 11.05 & 27.58 & 10.65 & 32.25\\
Overlapping image sets & 16.33 & 36.33 & 24.30 & 52.60\\
Without $\mathcal L_{\rm retain}$ & 15.80 & 35.98 & 23.90 & 52.90\\
\midrule
\textbf{MontageBridge} & 16.30 & 36.15 & 24.10 & 52.45\\
\bottomrule
\end{tabular*}
\end{table}

Drawing $\delta$ independently per set preserves consistency
within each set but makes the query distortion unpredictable
from the context. Sharing $\delta$ in Eq.~\eqref{eq:episode} raises Top-1 by
5.25 points on AJ and 13.45 on E2 (Tables~\ref{tab:components} and~S6).
The loss thus rewards corrections that transfer across images.

Removing the batch warp costs 6.23 and 16.35 points; a constant
correction costs 5.80 and 15.95 (Table~S6). Timing alone retains
most of the Top-1 gain and slightly improves Top-5, identifying
adaptive timing as the main contributor.

At fixed sampling times, mixing raises Top-1 by 0.30 points on AJ
and 0.10 on E2 (both intervals include zero). Top-5 rises by 0.33
on AJ and falls by 0.45 on E2 (Table~S8). For any difference $v$
between resampled channel vectors, orthonormality and bounded
coefficients give
$\|\kappa_m U\diag(c_m)V^\top v\|_2\leq 0.12\|v\|_2$.
Under a shared code, mixing in Eq.~\eqref{eq:response} thus preserves
at least 88\% of their Euclidean separation.

\begin{figure}[t]
\centering
\includegraphics[width=\columnwidth]{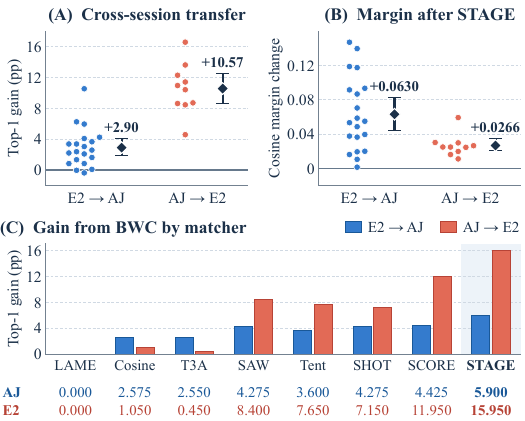}
\caption{BWC gains in (A) single-session Top-1, (B) aligned cosine
margin over the hardest negative and (C) Top-1 by matcher. A and B
show participants, means and 95\% paired bootstrap intervals (10,000
draws). B and C use pooled queries; Tent and SHOT update feature normalization.}
\label{fig:mechanism}
\end{figure}

\subsection{What Does the Batch Correction Capture?}

\begin{table}[!t]
\centering
\small
\caption{Accuracy (\%) by code source, refitting statistical STAGE.}
\label{tab:code}
\setlength{\tabcolsep}{3pt}
\begin{tabular*}{\columnwidth}{@{\extracolsep{\fill}}lrrrr@{}}
\toprule
& \multicolumn{2}{c}{E2 $\to$ AJ} & \multicolumn{2}{c}{AJ $\to$ E2}\\
\cmidrule(lr){2-3}\cmidrule(lr){4-5}
Correction & Top-1 & Top-5 & Top-1 & Top-5\\
\midrule
None & 10.40 & 25.83 & 8.15 & 27.00\\
Source mean descriptor & 10.28 & 25.80 & 7.90 & 26.50\\
Reversed sign $-c$ & 1.40 & 5.63 & 1.05 & 5.65\\
\midrule
Others, separate codes & 15.75 & 35.66 & 24.08 & 52.72\\
Others, mean code & 16.48 & 37.15 & 24.10 & 52.70\\
\textbf{Own batch} & 16.30 & 36.15 & 24.10 & 52.45\\
\bottomrule
\end{tabular*}
\end{table}

Using the source mean removes the gain; reversing $c$ lowers
Top-1 below 1.5\% (Table~\ref{tab:code}). Replacing one's code with
the mean of other target participants' codes raises Top-1 by 0.18
points on AJ and leaves it unchanged on E2 (Table~S17). One person's
EEG thus reveals a shift shared across the dataset.

Does this shift persist across sessions? For each half of 200
single-session queries, we estimate $c$ from the other 100 images
in another session of the same person. STAGE matches both halves
jointly. Top-1 rises by 2.90 and 10.57 points over $A_0$ alone
(Fig.~\ref{fig:mechanism}(A), Tables~S12--S14). On pooled queries,
the cosine margin over the strongest rival increases after STAGE
for all 30 participants (means $+.0630$ and $+.0266$;
Fig.~\ref{fig:mechanism}(B)). BWC improves Top-1 in both directions
for seven of eight matchers; LAME stays at chance (Fig.~\ref{fig:mechanism}(C)).
The benefit extends across stimuli, sessions and matching rules.

Sharing one code across 200 queries instead of predicting one per query
adds 2.80 Top-1 points on AJ ($[1.28,4.38]$) and 0.40 on E2
($[-0.40,1.40]$; Table~S9). With two session means per image for
100 of 200 candidates, BWC gains 2.58 and 8.00 points over STAGE
(Table~S18). The correction thus helps even when distinct queries
share a target.

\begin{figure}[t]
\centering
\includegraphics[width=\columnwidth]{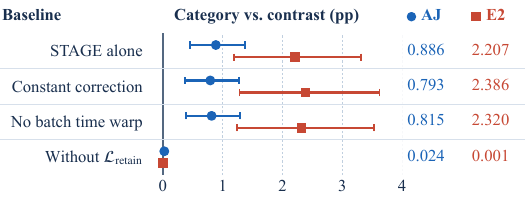}
\caption{Category gain minus contrast gain for BWC over each baseline
on 189 queries per participant. Points show target means and bars
paired 95\% bootstrap intervals. All conditions use statistical STAGE.}
\label{fig:category}
\end{figure}

\subsection{Which Image Differences Survive Correction?}

\begin{figure}[!t]
\centering
\includegraphics[width=\columnwidth]{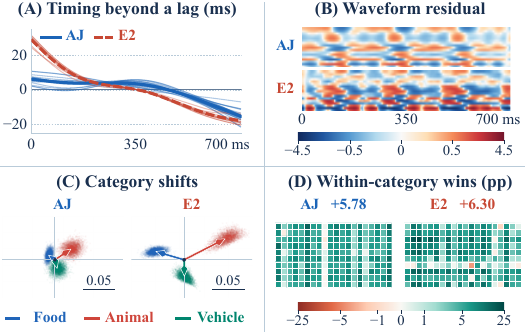}
\caption{Effect of BWC before STAGE, by target. (A) Sampling offsets
centered per person; thick lines show means. (B) Mean input minus
output by channel. (C) Batch-centered shifts in the source category
plane; clouds show 5,000 bootstrap means. (D) Same-image win rate
changes by participant pair (E2 rows, AJ columns). B and D use asinh
color scales. See Figs.~S13(B), S14(A), S10(B) and S16(B).}
\label{fig:response}
\end{figure}

\noindent\textbf{Category versus local contrast.}
We compare category wins within contrast-similarity deciles and
contrast wins at fixed category relation (Fig.~\ref{fig:teaser}(b)).
Over STAGE, the gain in category wins exceeds that in contrast
wins by 0.89 and 2.21 points (Holm $p=.002,.029$). This difference
persists against constant and unwarped controls and changes little
without $\mathcal L_{\rm retain}$ (Fig.~\ref{fig:category}). The
preference for related images thus tracks adaptive timing more
closely than the retention loss.

\noindent\textbf{Shared correction, distinct responses.}
Beyond a constant shift, median root mean square offsets reach 6.30 and
12.12\,ms (Fig.~\ref{fig:response}(A)). A small shift changes amplitude
in proportion to local slope, so the same warp affects channels
and stimuli differently (Fig.~\ref{fig:response}(B), Fig.~S9(A)).
After centering, category embeddings move in distinct directions
(Fig.~\ref{fig:response}(C)).
For 29 of 30 participants, shifts favor the matching source category
center on average (Table~S24). We then rank source EEG by similarity
to target EEG after inference. For all 30 participants, the same
image outranks related images more often ($+5.78$ and $+6.30$
points; Fig.~\ref{fig:response}(D), Table~S25). The gain in category
alignment thus coexists with finer distinctions within categories.

\noindent\textbf{From discrimination to retrieval.}
Global distance correlations change little (Table~S15). Before
STAGE, the closest rival widens its lead on E2 (Fig.~S5). After
alignment it still leads on average, but the gap shrinks on both
targets (Table~S16). Adding BWC to STAGE moves the correct image
into the top five for 656 queries on AJ and 607 on E2, and out of
the top five for 243 and 98 queries, respectively (Fig.~S12(B)).
Retrieval thus improves most clearly among close alternatives.

\begin{table}[!t]
\centering
\small
\setlength{\tabcolsep}{1.5pt}
\caption{E2 $\to$ AJ accuracy (\%) with statistical STAGE. Each row
shares a source fit. Only the fused model uses $A_0$.}
\label{tab:backbone}
\begin{tabular*}{\columnwidth}{@{\extracolsep{\fill}}lrrrrrr@{}}
\toprule
& \multicolumn{2}{c}{None} & \multicolumn{2}{c}{Envelope lag} & \multicolumn{2}{c}{BWC}\\
\cmidrule(lr){2-3}\cmidrule(lr){4-5}\cmidrule(lr){6-7}
Model & Top-1 & Top-5 & Top-1 & Top-5 & Top-1 & Top-5\\
\midrule
Fused & 10.40 & 25.83 & 15.60 & 34.45 & \textbf{16.30} & \textbf{36.15}\\
RPA~\cite{jin2026rpa} & 1.55 & 6.30 & 1.03 & 4.48 & \textbf{10.05} & \textbf{24.93}\\
SAMGA~\cite{jiang2026samga} & 2.03 & 8.15 & 0.80 & 3.50 & \textbf{8.55} & \textbf{24.33}\\
UBP~\cite{wu2025ubp} & 2.33 & 8.43 & 0.83 & 4.00 & \textbf{6.48} & \textbf{20.63}\\
NICE~\cite{song2024nice} & 1.60 & 7.68 & 0.75 & 4.03 & \textbf{4.60} & \textbf{16.00}\\
\bottomrule
\end{tabular*}
\end{table}

\subsection{When Does a Single Lag Suffice?}

\begin{table}[!t]
\centering
\small
\caption{Accuracy (\%) with the fused encoder and statistical STAGE.
Only envelope alignment searches integer lags in $[-r,r]$.}
\label{tab:lag-radius}
\setlength{\tabcolsep}{1.5pt}
\begin{tabular*}{\columnwidth}{@{\extracolsep{\fill}}llrrrrrrrr@{}}
\toprule
& & \multicolumn{7}{c}{Envelope lag search radius $r$} & \\
\cmidrule(lr){3-9}
Target & Rank & 5 & 8 & 10 & 12 & 15 & 20 & 25 & BWC\\
\midrule
AJ & Top-1 & 14.60 & 15.50 & 15.60 & 15.55 & 15.88 & 14.90 & 14.68 & \textbf{16.30}\\
   & Top-5 & 32.85 & 34.85 & 34.45 & 34.08 & 35.25 & 33.70 & 33.20 & \textbf{36.15}\\
\midrule
E2 & Top-1 & 12.55 & 18.25 & 20.95 & 21.00 & 17.05 & 0.10 & 0.05 & \textbf{24.10}\\
   & Top-5 & 31.50 & 43.05 & 47.85 & 47.75 & 38.20 & 0.40 & 0.45 & \textbf{52.45}\\
\bottomrule
\end{tabular*}
\end{table}

BWC gains 0.70 Top-1 points on AJ ($[-0.45,2.20]$) and
3.15 on E2 ($[0.65,6.65]$) over a $\pm10$-sample lag search.
Widening the search to $\pm25$ costs under one point on AJ but
20.90 on E2 (Table~\ref{tab:lag-radius}).

On E2, nine of ten lags are negative at $r=10$, yet all ten
fall between $+21$ and $+25$ at $r=25$ (Fig.~S8(b)). With
quarter-sample steps, Top-1 still falls from 21.00\% to 0.05\%.
A closer envelope match can impair image discrimination.

A learned shift yields 15.85\% and 22.40\% Top-1. Dilation
also adjusts peak spacing, nearly matching BWC on AJ (16.25\%)
but trailing by 1.85 points on E2 (Table~S19). With four mixing
terms, zero, one and three harmonics yield 22.20\%, 23.70\%
and 24.10\% on E2 (Holm $p\geq .070$ versus BWC). One harmonic
maximizes Top-5 (53.00\%) and captures most of the Top-1
gain beyond affine timing.

On E2, warps from the training distribution reduce Top-1 by
4.90 points with lag and 1.49 with BWC (Table~S21). Across
18 piecewise linear warps, this gap narrows to 0.63 points and
both targets' intervals include zero (Tables~S22--S23). BWC's
advantage is clearest for distortions seen in training.

Across four other encoders, lag hurts retrieval but BWC gains
3.00--8.50 Top-1 points over STAGE (Table~\ref{tab:backbone}).
Each frozen encoder guides its own correction (Table~S5).

\noindent\textbf{What should a correction preserve?}
BWC reduces the envelope mismatch but increases the channel
power mismatch (Fig.~S3). Matching channel covariances after
lag correction costs 3.15 and 11.10 Top-1 points (Table~S8).
Before STAGE, matching feature means and covariances reduces
same-category wins, whereas BWC increases them (Fig.~S11).
Retrieval rewards preserving distinctions between images, even
when some source and target statistics diverge.
\section{Conclusion}
\label{sec:conclusion}

MontageBridge estimates a shared waveform correction from one
participant's unlabeled EEG. Training on image sets that share a
distortion teaches BWC to correct shifts that recur across recordings.
The correction transfers across images, sessions and participants
within a dataset. With statistical STAGE, MontageBridge improves
Top-1 for 26 of 30 participants, reaching 16.30\% on Alljoined and
24.10\% on THINGS-EEG2. Most of this gain comes from adjusting
response timing before pooling. Applying the shared correction
separately to each waveform helps the frozen encoder distinguish
images even within the same category.

\onecolumn
\nolinenumbers
\setcounter{figure}{0}
\setcounter{table}{0}
\setcounter{equation}{0}
\renewcommand{\theHfigure}{supp.\arabic{figure}}
\renewcommand{\theHtable}{supp.\arabic{table}}
\renewcommand{\theHequation}{supp.\arabic{equation}}
\makeatletter
\let\maketitle\ReviewMakeTitle
\let\ieeeconf@@maketitle\ReviewTitleBlock
\makeatother
\title{MontageBridge: Test-Time Neural Response Harmonization\texorpdfstring{\\}{ }for Cross-Dataset EEG-to-Image Retrieval\texorpdfstring{\\}{: }Supplementary Material}
\renewcommand{\thefigure}{S\arabic{figure}}
\renewcommand{\thetable}{S\arabic{table}}
\maketitle
\begingroup
\setlength{\intextsep}{5pt}
\begin{figure}[!ht]
\centering
\includegraphics[width=.965\textwidth]{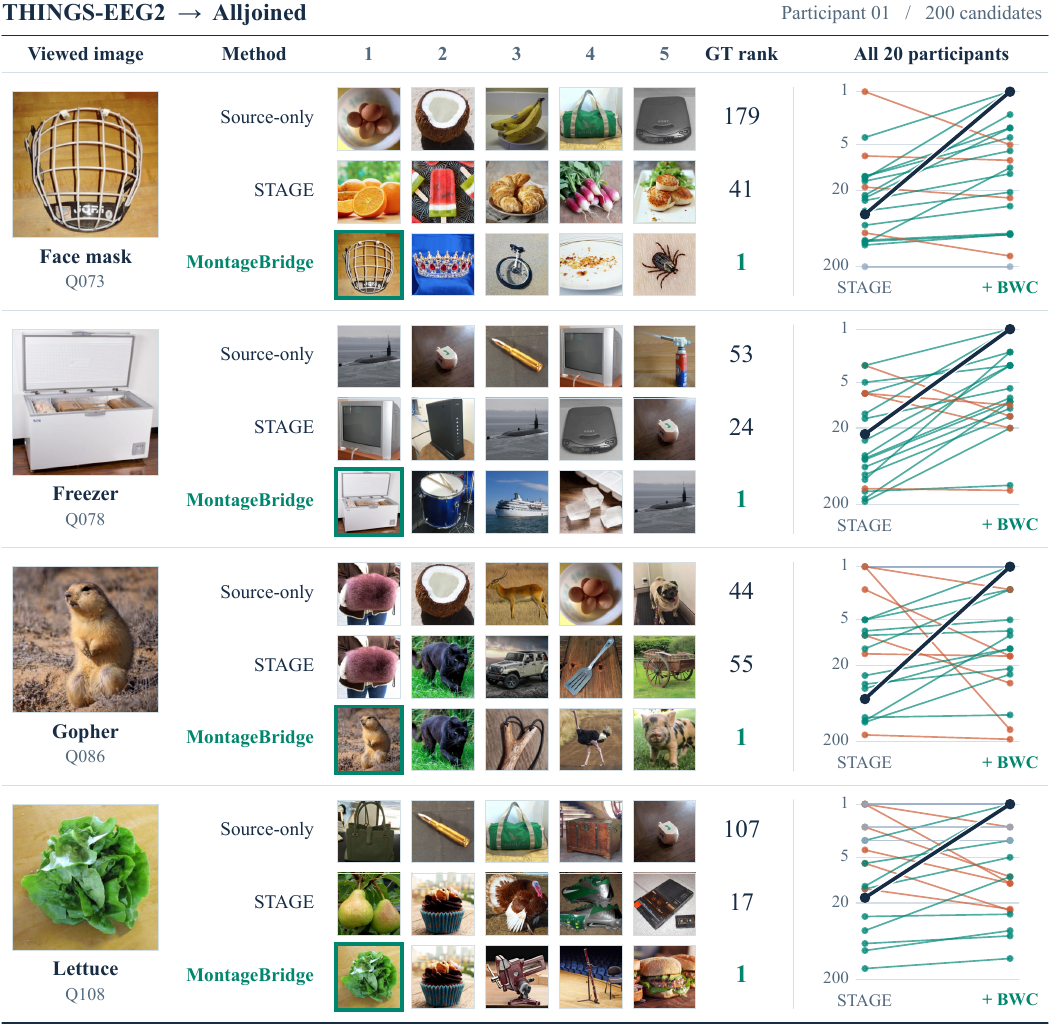}
\caption{THINGS-EEG2 $\to$ Alljoined. For participant 01 in each cohort,
seven of 200 images move from outside STAGE's top five to first with BWC
in both directions. Figure~3 shows the first in gallery order; we show
the next four. Teal frames mark the target (GT). Source-only uses prototype
cosine. At right, navy tracks participant 01 on a log scale; teal, orange
and gray mark better, worse and unchanged ranks for others.}
\label{fig:gallery-aj}
\end{figure}
\clearpage
\begin{figure}[!ht]
\centering
\includegraphics[width=.965\textwidth]{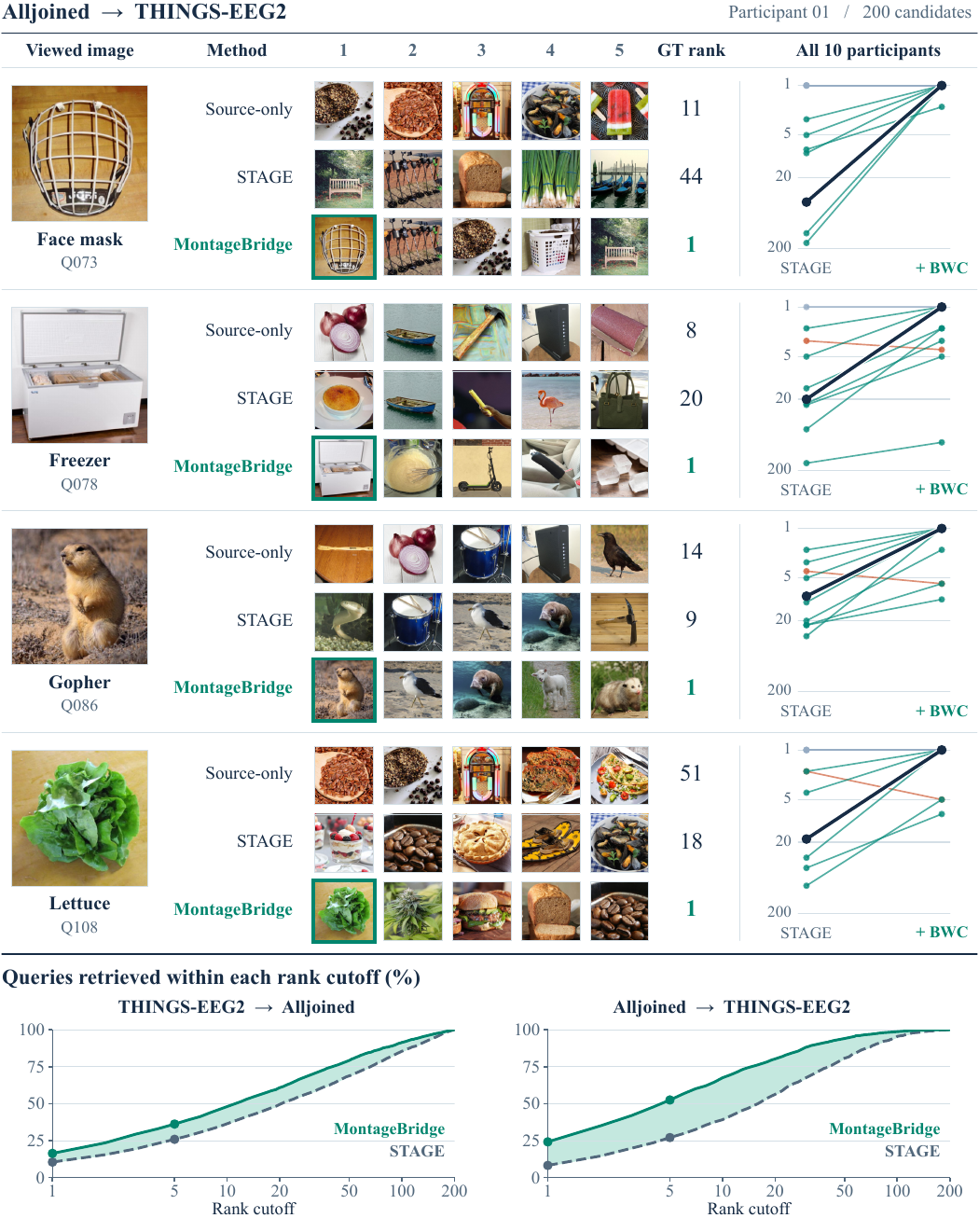}
\caption{Alljoined $\to$ THINGS-EEG2. The four selected recoveries in
Fig.~\ref{fig:gallery-aj} are shown here for the reverse direction.
The cumulative curves below include all 4,000 Alljoined and 2,000
THINGS-EEG2 queries. Dots mark Top-1 and Top-5 on a logarithmic rank axis.}
\label{fig:gallery-e2}
\end{figure}
\clearpage
\endgroup
\section*{Cross-Dataset Retrieval}
For participant 01, BWC moves the face mask from 41st on Alljoined
(AJ) and 44th on THINGS-EEG2 (E2) to first on both
(Figs.~\ref{fig:gallery-aj} and~\ref{fig:gallery-e2}). Across participants,
the number retrieving this image in the top five rises from 2 to 8 of 20
on AJ and from 5 to 10 of 10 on E2. Figure~\ref{fig:atlas-retrieval}(B)
shows both gains and losses across the full gallery.

\paragraph*{Matching with a frozen encoder}
Table~\ref{tab:supp-acquisition} uses the same frozen encoder and
200 unlabeled queries and candidates per participant. We reset each
method between participants. Visual cosine and both calibration paths
rank visual embeddings; other methods rank predicted EEG prototypes.
After matching feature moments, statistical STAGE alternates balanced
transport and soft Procrustes alignment for three rounds, then recomputes
the transport plan to rank candidates by mass. We divide squared Euclidean
distances by the median squared distance between gallery prototypes and
set the entropy coefficient $\varepsilon=0.035$. Log-domain Sinkhorn
iterations stop when the column marginal error falls below $10^{-8}$
in $\ell_2$ norm. If the error persists after 20,000 iterations, we
solve the dual directly.
MontageBridge adds BWC after per-record alignment $A_0$ and before encoding.
Tent and SHOT update an
added 1,024-dimensional feature-BN head for 40 steps; SHOT uses its
information-maximization objective. Optimized STAGE updates its feature
adapter for 40 steps.
SCORE performs coordinate recovery at test time. SAW denotes the
subject-adaptive whitening step of SATTC. We also evaluate the complete
SATTC procedure and an untrained TCR reference. T3A uses gallery classifier templates
with support count 20 and temperature .07 on one full target batch.
Moment matching retains the first step of SCORE, aligning feature means and variances. LAME treats gallery
prototypes as classes, with cosine temperature .07, RBF affinity
($K=5$), unit pairwise weight and at most 100 iterations.

\paragraph*{Population relay}
At test time, CHORUS aligns EEG to population responses predicted
by ridge regression from the final image embeddings, then recomputes
assignments and aligns to the embeddings themselves. Direct calibration
skips the population step. Both use CSLS with ten neighbors for ranking.
The relay adds 1.175 Top-5 points on AJ and 0.850 on E2 over direct
calibration, with little change in Top-1.

\begin{table}[h]
\centering
\small
\setlength{\tabcolsep}{5pt}
\caption{Mean accuracy (\%) with a shared frozen EEG encoder across 20 AJ and 10 E2 participants.}
\label{tab:supp-acquisition}
\begin{tabular*}{\textwidth}{@{\extracolsep{\fill}}llrrrr@{}}
\toprule
& & \multicolumn{2}{c}{E2 $\to$ AJ} & \multicolumn{2}{c}{AJ $\to$ E2}\\
\cmidrule(lr){3-4}\cmidrule(lr){5-6}
Method & Setting & Top-1 & Top-5 & Top-1 & Top-5\\
\midrule
Source-only & Visual & 4.200 & 14.275 & 2.050 & 10.150\\
Source-only & Prototype & 4.300 & 15.175 & 1.750 & 9.200\\
CSLS & EEG prototypes & 6.150 & 18.725 & 2.600 & 11.450\\
Moment matching & -- & 7.450 & 20.375 & 4.100 & 15.200\\
T3A & -- & 4.400 & 10.225 & 1.750 & 5.200\\
LAME & Gallery classes & 0.500 & 13.775 & 0.500 & 8.150\\
Tent & Feature BN & 7.675 & 21.050 & 3.500 & 14.650\\
SHOT & Feature BN & 7.575 & 21.300 & 4.000 & 14.700\\
SATTC & Whitening & 7.175 & 19.525 & 3.400 & 12.500\\
SATTC & Complete & 6.850 & 19.275 & 3.300 & 12.100\\
SCORE & -- & 9.725 & 24.475 & 6.400 & 20.900\\
Direct calibration & Visual & 9.650 & 23.450 & 10.650 & 30.750\\
CHORUS & Population relay & 9.725 & 24.625 & 10.550 & 31.600\\
STAGE & Statistical & 10.400 & 25.825 & 8.150 & 27.000\\
STAGE & 40 steps & 9.900 & 25.175 & 8.050 & 26.400\\
TCR & Untrained & 7.150 & 19.925 & 3.350 & 12.500\\
MontageBridge & Frozen & \textbf{16.300} & \textbf{36.150} & \textbf{24.100} & \textbf{52.450}\\
\bottomrule
\end{tabular*}
\end{table}

\paragraph*{Adapting the EEG encoder}
Table~\ref{tab:supp-hstta} compares five objectives on the same encoder
and gallery. We implement HSTTA and global alignment from the published equations.

\begin{table}[h]
\centering
\small
\setlength{\tabcolsep}{5pt}
\caption{Mean accuracy across participants (\%). The five baselines update
LoRA and normalization parameters in the EEG encoder rather than a feature
normalization head. Scores for frozen MontageBridge are from Table~\ref{tab:supp-acquisition}.}
\label{tab:supp-hstta}
\begin{tabular*}{\textwidth}{@{\extracolsep{\fill}}llrrrr@{}}
\toprule
& & \multicolumn{2}{c}{E2 $\to$ AJ} & \multicolumn{2}{c}{AJ $\to$ E2}\\
\cmidrule(lr){3-4}\cmidrule(lr){5-6}
Method & Setting & Top-1 & Top-5 & Top-1 & Top-5\\
\midrule
Global alignment & LoRA & 10.350 & 26.950 & 4.600 & 16.750\\
Tent & LoRA + global alignment & 8.225 & 23.150 & 0.950 & 5.050\\
SHOT & LoRA + global alignment & 10.850 & 26.450 & 10.450 & 25.750\\
Soft contrastive & LoRA + global alignment & 11.150 & 27.025 & 9.500 & 29.000\\
HSTTA & LoRA & 10.350 & 26.950 & 7.850 & 25.450\\
\midrule
MontageBridge & Frozen & \textbf{16.300} & \textbf{36.150} & \textbf{24.100} & \textbf{52.450}\\
\bottomrule
\end{tabular*}
\end{table}
\clearpage
\section*{Encoder Adaptation and Inference Cost}
\paragraph*{Shared adaptation parameters}
The five objectives in Table~\ref{tab:supp-hstta} update rank-16 LoRA
($\alpha=16$) on linear and ungrouped 1D convolutional layers, plus
normalization and temporal affine parameters. For each participant and
objective we reset the model and AdamW (learning rate .001, weight decay
.01, seed 2025). We use the full unlabeled batch for 50 epochs on AJ or
200 on E2, with a fixed gallery, dropout disabled and FP32 scoring.

\paragraph*{Hierarchy and session calibration}
HSTTA constructs a Ward hierarchy over the prototype gallery and uses
cross-session consistency calibration (CSCC), reciprocal hierarchical
backoff, hierarchical anchors and grouped supervision.
We compute four session means from each dataset's session labels and
weight them by trial count to recover the pooled input.
Temperatures are .002 on Alljoined and .02 on EEG2,
with CSCC target levels .5 and .75, respectively.
We draw 256 anchor samples once and repeat localization every five
epochs. At $\theta=1$, the full support of the softmax selects the
root of the hierarchy.

\paragraph*{Matched objectives}
Global alignment alone matches per-dimension means
and standard deviations of rescaled EEG embeddings to the gallery.
The Tent, SHOT and soft contrastive settings add entropy,
information-maximization and a CLIPTTA-inspired soft contrastive objective,
respectively, to global alignment.
Their loss weights use epoch-zero gradient norms, with multipliers
1 on Alljoined and .1 on EEG2. Each setting uses the same LoRA/norm
parameter subset and dataset-specific schedule as HSTTA.

\subsection*{Time and Memory per Participant}
Table~\ref{tab:supp-efficiency} compares nine methods on the
same NVIDIA A800 GPU and four CPU threads, over all 20 Alljoined and 10 EEG2
targets. Every call processes the full 200-query batch and 200-image gallery.
For each method and participant, we measure three runs after one warm-up.
We report the cohort mean of the participant-level median runtimes.

With the model and gallery in memory, timing starts with preprocessed
EEG on the CPU and ends at ranking. It includes transfers, encoding,
adapter and optimizer setup, adaptation and matching. HSTTA also encodes
and calibrates the four session means, computed before timing.

\begin{table}[h]
\centering
\small
\setlength{\tabcolsep}{5pt}
\caption{Top-1 accuracy (\%) during timing, seconds per batch and mean peak
GPU memory allocated (MiB), excluding reserved but unused memory.
MontageBridge reserves 222\,MiB in both directions.
MontageBridge matched the reference Top-1 and Top-5 counts for every
participant. SATTC whitening and SCORE yielded different accuracies
in these GPU runs; Table~\ref{tab:supp-acquisition} gives their reference scores.}
\label{tab:supp-efficiency}
\begin{tabular*}{\textwidth}{@{\extracolsep{\fill}}llrrrrrr@{}}
\toprule
& & \multicolumn{3}{c}{E2 $\to$ AJ} & \multicolumn{3}{c}{AJ $\to$ E2}\\
\cmidrule(lr){3-5}\cmidrule(lr){6-8}
Method & Setting & Top-1 & Time (s) & GPU (MiB) & Top-1 & Time (s) & GPU (MiB)\\
\midrule
Source-only & Prototype & 4.300 & 0.0062 & 173.217 & 1.750 & 0.0062 & 173.111\\
SATTC & Whitening & 7.400 & 0.2420 & 173.217 & 3.550 & 0.2410 & 173.111\\
SCORE & Recovery & 9.550 & 0.4791 & 173.217 & 6.450 & 0.4581 & 173.111\\
Tent & Feature BN & 7.675 & 0.1007 & 173.217 & 3.500 & 0.1029 & 173.111\\
SHOT & Feature BN & 7.575 & 0.1109 & 173.217 & 4.000 & 0.1111 & 173.111\\
STAGE & Statistical & 10.400 & 2.2550 & 173.217 & 8.150 & 2.4528 & 173.111\\
STAGE & 40 steps & 9.900 & 7.0469 & 173.217 & 8.050 & 8.1754 & 173.111\\
HSTTA & LoRA & 10.350 & 0.7566 & 307.792 & 7.850 & 6.2184 & 309.877\\
MontageBridge & Frozen & 16.300 & 2.5056 & 182.236 & 24.100 & 2.4374 & 182.130\\
\bottomrule
\end{tabular*}
\end{table}

Adding BWC to statistical STAGE increases peak allocation by
9.019\,MiB. A single forward pass estimates the shared correction,
keeping runtime near that of statistical STAGE and below that of
40-step STAGE. SCORE and SATTC whitening are faster on both targets.

\paragraph*{Parameters used at deployment}
The source EEG encoder has 2,789,257 parameters, including 789,504 in
the three auxiliary heads. The global representation uses the shared
temporal windows but omits these heads. The nine-output estimator
adds 52,489 parameters, giving 2,052,242 on the EEG path. These counts exclude
the visual branch, gallery and statistical matcher.
\clearpage
\section*{Source Training of the Fused Encoder}
\paragraph*{Visual supervision}
We extract a patch grid $X_j^{\mathrm{img}}\in\R^{D_p\times H_p\times W_p}$
from layer $\ell_p$ of a frozen vision transformer. The residual branch $R$
uses kernels $\mathbf k_p$ and hidden width $D_a$, with GroupNorm ($G_a$
groups) and GELU after each convolution. Spatial averaging and linear
projection $p$ give the unit visual target
$r_j=\nu(p(\operatorname{AvgPool}(X_j^{\mathrm{img}}+R(X_j^{\mathrm{img}}))))$.
We jointly train $R$, $p$, a temporary EEG branch with unit outputs $e_i$,
and a temperature initialized at $\tau_{\rm RPA}^{\rm init}$ by averaging
row and column cross-entropies of $e_i^\top r_j/\tau_{\rm RPA}$ with
diagonal positives. We then freeze the image branch.

\paragraph*{Temporal pooling and fusion}
A pointwise convolution mixes electrodes into $D_m$ channels. Parallel
depthwise-separable convolutions with widths $\mathbf k_t$ yield $D_f$
concatenated channels. Each of the $|\mathcal V|$ windows has $B_h$ soft bins with
bounded learned offsets to the initial center $\mu_v^{\rm win}$ and
width $\sigma_v^{\rm win}$. Pooling, linear projection and GELU yield
$h_i^v\in\R^{D_h}$. For window scores $s_i$, the global head concatenates
$(\alpha_{\rm base}+\alpha_{\rm scale}\operatorname{softmax}_v(s_i))h_i^v$
over windows before projection and a residual connection. Window
normalization uses fixed source statistics at deployment.

\paragraph*{Encoder objective}
We train a separate EEG encoder on pairs of participants viewing the
same images. The global head uses clean and augmented records; auxiliary heads use
augmented records. Each retrieval loss combines source-bank cross-entropy
against visual targets at temperature $\tau_s$ with moment matching
weighted by $\lambda_{\rm mom}$. We weight the mean auxiliary loss by
$\lambda_{\rm aux}$, timing equivariance and clean timing identity by
$\lambda_{\rm eq}$ and $\lambda_{\rm id,A}$, and the cosine loss between
augmented temporal views and the partner's clean views by $\lambda_{\rm agr}$.

\paragraph*{Record perturbations}
We shift each waveform by an integer drawn uniformly from $[-4,4]$
samples and scale its sampling coordinates about sample 87 by a factor
drawn uniformly from $[.9,1.1]$. We mix in a five-sample moving average
with a weight drawn uniformly from $[0,.25]$. Channel log-gains follow
a zero-mean normal distribution with standard deviation .15, clipped
to $[-.4,.4]$.

\paragraph*{Cross-participant augmentation}
Let $C_a$ and $C_b$ be channel covariances computed across normalized
records and time samples in the augmented and partner batches, respectively.
We replace each covariance by $.9C+.1I$ and mix the augmented waveform
equally with its recolored version $C_b^{1/2}C_a^{-1/2}x$.
In each of the three temporal windows, we interpolate the augmented
feature means and standard deviations toward those of the partner's
clean record for the same image. The interpolation weight is uniform on
$[.2,.8]$ per record and window, shared across channels. We normalize
window weights at each time point to combine the transformed features.

\section*{Sensitivity to Source Training Seeds}
The first seed pair in Table~\ref{tab:seed-stability} gives the main results.
For each of two additional pairs we retrain both RPA branches, the fused
encoder including $A_0$ and BWC, and recompute the source references.
ViT-H/14 inputs, spatial bases and test cohorts remain fixed. Within a pair,
the two conditions share the encoder and gallery. We refit statistical STAGE
on each participant's 200 queries with and without BWC.

\begin{table}[!ht]
\centering\small
\caption{Retrieval across training seeds. Each pair lists the source retriever
seed followed by the BWC seed. We average accuracy (\%) across participants
within each run and report the gain from adding BWC in percentage points (pp).
Summary rows give the mean and sample standard deviation across the three runs.}
\label{tab:seed-stability}
\begin{tabular*}{\textwidth}{@{\extracolsep{\fill}}llrrrrrr@{}}
\toprule
& & \multicolumn{2}{c}{STAGE without BWC (\%)} &
\multicolumn{2}{c}{STAGE with BWC (\%)} & \multicolumn{2}{c}{Gain (pp)}\\
\cmidrule(lr){3-4}\cmidrule(lr){5-6}\cmidrule(l){7-8}
Transfer & Seed pair & Top-1 & Top-5 & Top-1 & Top-5 & Top-1 & Top-5\\
\midrule
E2 $\to$ AJ & 2025/3201 & 10.400 & 25.825 & 16.300 & 36.150 & $+5.900$ & $+10.325$\\
 & 2026/3301 & 9.750 & 25.175 & 14.825 & 35.225 & $+5.075$ & $+10.050$\\
 & 2027/3401 & 9.800 & 25.100 & 15.400 & 36.100 & $+5.600$ & $+11.000$\\
\addlinespace
 & Mean $\pm$ SD & $9.98\pm0.36$ & $25.37\pm0.40$ & $15.51\pm0.74$ & $35.83\pm0.52$ & $+5.53\pm0.42$ & $+10.46\pm0.49$\\
\midrule
AJ $\to$ E2 & 2025/3201 & 8.150 & 27.000 & 24.100 & 52.450 & $+15.950$ & $+25.450$\\
 & 2026/3301 & 9.100 & 25.850 & 23.700 & 53.350 & $+14.600$ & $+27.500$\\
 & 2027/3401 & 7.750 & 25.600 & 21.250 & 51.300 & $+13.500$ & $+25.700$\\
\addlinespace
 & Mean $\pm$ SD & $8.33\pm0.69$ & $26.15\pm0.75$ & $23.02\pm1.54$ & $52.37\pm1.03$ & $+14.68\pm1.23$ & $+26.22\pm1.12$\\
\bottomrule
\end{tabular*}
\end{table}

Both metrics improve in every pair. Even the smallest Top-1 gains
reach 5.075 points on AJ and 13.500 on E2. Pairing by source fit
reduces the observed variation relative to absolute Top-1 accuracy:
the standard deviation falls from 0.74 to 0.42 points on AJ and from
1.54 to 1.23 on E2.
\clearpage
\section*{Waveform Correction and Encoder Parameters}
We select electrodes by name for each participant, in the order
P7, P5, P3, P1, Pz, P2, P4, P6, P8, PO7, PO3, POz, PO4, PO8, O1, Oz,
O2. The comparison uses these shared axes throughout.

\small
\noindent\begin{tabular*}{\textwidth}{@{\extracolsep{\fill}}p{.28\textwidth}p{.69\textwidth}@{}}
\toprule
Symbol & Definition and value\\
\midrule
\multicolumn{2}{l}{\textit{Shared dimensions and visual adapter}}\\*
$C,T,N,M_s$ & 17 named posterior electrodes; 175 samples at 250 Hz ($[0,0.7)$ s); 200 queries and 200 candidates; 16,540 training images per source participant in either direction.\\
$D_p,H_p,W_p,\ell_p,D$ & Grid $1280\times16\times16$ from ViT-H/14 layer 11; output dimension 1024.\\
$\mathbf k_p,D_a,G_a$ & Kernels $1\times1$, $3\times3$, $1\times1$; hidden width 256; 32 GroupNorm groups.\\
$\tau_{\rm RPA}^{\rm init}$ & 0.07; RPA learns the log inverse temperature.\\
\addlinespace
\multicolumn{2}{l}{\textit{Record preprocessing, EEG encoder, and prototypes}}\\*
EEG encoder training seed & 2025 for Table~1 of the main paper; see Table~\ref{tab:seed-stability} for additional fits.\\
$A_0$ & Affine warp from a 16-value amplitude envelope and a 32-unit GELU hidden layer with tanh outputs; log-scale and shift bounds 0.15 and 12 samples, about $t_\star$. Reflected interpolation precedes channel centering and record RMS normalization.\\
$|\mathcal V|,D_m,\mathbf k_t,D_f$ & Three temporal views plus the global view; pointwise width 32; temporal kernel widths 7, 15, 31; concatenated width 96.\\
$\mu_v^{\rm win},\sigma_v^{\rm win}$ & Initial centers (100, 275, 525) ms and widths (85, 105, 150) ms; bounded center and relative-width adjustments of $\pm25$ ms and $\pm20\%$.\\
$B_h,D_h$ & Six Gaussian bins per window, uniformly offset from $-1.25$ to $1.25$ window widths, with bin widths 0.4 times the window width; 256 features per window.\\
$\alpha_{\rm base},\alpha_{\rm scale}$ & 0.5 and 1.5.\\
$\tau_s,\lambda_{\rm mom},\lambda_{\rm aux}$ & Fixed retrieval temperature 0.07; weights 0.01 and 0.2.\\
$\lambda_{\rm eq},\lambda_{\rm id,A},\lambda_{\rm agr}$ & 0.05, 0.01, and 0.05.\\
$\lambda_{\rm ridge}$ & $\max(0.01\,\operatorname{tr}(\Sigma_r)/D,10^{-12})$, where $\Sigma_r=M_s^{-1}\sum_{j=1}^{M_s}(r_j-\bar r)(r_j-\bar r)^\top$ and $\bar r$ is the source image-vector mean.\\
\addlinespace
\multicolumn{2}{l}{\textit{Waveform correction}}\\*
BWC training seed & 3201 for the main comparison.\\
$|B_c|,|B_q|,p_{\rm id}$ & 200 context and up to 200 disjoint query records; identity probability 0.10. Learning rate $10^{-4}$, weight decay 0.01, gradient clipping at 1.\\
$D_d,\mathcal I,D_{\rm env}$ & 271 entries: 17 log powers, 136 pair correlations, 51 log-relative powers for $[0,50)$, $[50,100)$, $[100,175)$, 16 envelope values, and 51 log-relative filter-residual powers.\\
$\kappa_d,f_\phi,c(B)$ & Clipping $[-4,4]$; GELU MLP 271--128--128--9 with tanh output. Source descriptor scales have a 0.05 floor.\\
$K_{\rm warp},t_\star,\kappa_r,\kappa_s,\kappa_w$ & Three local terms; center at sample 87; log-scale 0.08; shift and local bounds 10 and $2/k$ samples for harmonic $k$.\\
$\kappa_m,U,V$ & Residual scale 0.12; four mixing coefficients after temporal resampling. $U=U_0$ and $V=V_0$ are fixed across batches.\\
$D_\delta$ & Source perturbations: 5 temporal terms, 17 log gains, 4 mixing terms and 15 filter terms (3 gains and 12 mixing terms). Translation is uniform over $\pm10$ samples; the other 40 coefficients are uniform in $[-0.7,0.7]$. Log-gain scale 0.20; mixing and filter scales 0.12.\\
$\mathbf f_r$ & The three filters use taps $(.25,.5,.25)$, $(.1,.2,.4,.2,.1)$ and $(0,0,.15,.25,.6)$ in that order, with cross-correlation and reflected boundaries.\\
Deployment and loss & Five timing and four mixing coefficients. The code penalty divides their squared norm by 41 for all output widths.\\
$\lambda_{\rm phase},\lambda_{\rm retain},\lambda_{\rm signal},\lambda_{\rm identity},\lambda_{\rm code}$ & 0.1, 0.5, 0.2, 0.02, and 0.001.\\
\bottomrule
\end{tabular*}
\normalsize

For direct mixing ($r=0$) and the three simulated filter residuals ($r=1,2,3$), the fixed $U_r,V_r$ are formed by
splitting the reduced QR basis of a Gaussian $17\times8$ matrix into two
blocks of four columns (seed 3201).
\clearpage
\section*{Retrieval-Guided Correction across EEG Encoders}
Envelope alignment selects a shift from signal energy alone. BWC learns
which waveform changes improve retrieval through a given frozen encoder.
We train a separate BWC for each encoder on the same 165,400 E2 records.
All four omit $A_0$ and use identical envelope offsets for each participant.

\begin{table}[h]
\centering
\small
\setlength{\tabcolsep}{2pt}
\caption{E2 $\to$ AJ with statistical STAGE (20 participants,
200 queries and 200 candidates each). Accuracy is in \%. Top-1 gain
compares BWC with no correction in percentage points. W/T/L counts
participants with higher, equal and lower Top-1.}
\label{tab:supp-native}
\begin{tabular*}{\textwidth}{@{\extracolsep{\fill}}lrrrrrrrr@{}}
\toprule
& \multicolumn{2}{c}{None} & \multicolumn{2}{c}{Envelope lag} &
\multicolumn{2}{c}{BWC} & \multicolumn{2}{c}{Top-1 gain}\\
\cmidrule(lr){2-3}\cmidrule(lr){4-5}\cmidrule(lr){6-7}\cmidrule(lr){8-9}
Model & Top-1 & Top-5 & Top-1 & Top-5 & Top-1 & Top-5 & Mean [95\% CI] & W/T/L\\
\midrule
RPA & 1.550 & 6.300 & 1.025 & 4.475 & \textbf{10.050} & \textbf{24.925} & $8.500\ [4.425,13.175]$ & 17/2/1\\
SAMGA & 2.025 & 8.150 & 0.800 & 3.500 & \textbf{8.550} & \textbf{24.325} & $6.525\ [3.650,9.700]$ & 16/3/1\\
UBP & 2.325 & 8.425 & 0.825 & 4.000 & \textbf{6.475} & \textbf{20.625} & $4.150\ [2.500,5.900]$ & 16/2/2\\
NICE & 1.600 & 7.675 & 0.750 & 4.025 & \textbf{4.600} & \textbf{16.000} & $3.000\ [1.575,4.600]$ & 16/2/2\\
\bottomrule
\end{tabular*}
\end{table}

For all four encoders, envelope alignment lowers Top-1 relative to
uncorrected input, whereas BWC raises it by 3.000--8.500 points
(Table~\ref{tab:supp-native}). The same lag rule helps the fused model
after $A_0$ (Table~\ref{tab:supp-input-controls}). The usefulness of an
envelope shift therefore depends on the retrieval pipeline.

RPA retains its native H14 visual branch and the 25-epoch source
checkpoint. SAMGA retains its TSConv encoder, projectors, shared and
subject-aware branches, and five-layer InternViT CLS visual supervision.
SAMGA uses 50 epochs, batch size 1,024 and seed 2025; its learning rate changes from
$10^{-4}$ to $5\times10^{-5}$, with an MMD weight schedule from .9 to .5.
Without STAGE, visual and prototype cosine give Top-1/5 of
0.600/2.975 and 0.575/3.150\% for RPA, and 1.125/5.275 and
1.075/4.750\% for SAMGA.

We train one UBP and one NICE model across participants for 50 epochs
(seed 2025, batches of up to 1,024 from one participant). UBP varies
image blur during training (AdamW, $10^{-4}$). NICE uses a 17-channel
spatial kernel and an $840$-to-$1{,}024$ projection (Adam, $2\times10^{-4}$).
Both use CLIP RN50 features at medium blur for the reference and gallery;
NICE also uses this level throughout training.

Each model fits its own centered ridge map with intercept and trains
BWC for six epochs (4,980 updates, seed 3201) on 200 context records
and up to 200 disjoint queries per episode. Masks over $[0,200)$,
$[200,400)$ and $[400,700)$\,ms supply auxiliary views through the same
encoder in place of the fused model's learned temporal heads. Retrieval
uses only the global output. Intervals in Table~\ref{tab:supp-native}
resample paired participants at fixed source fit.

\section*{What the Waveform Operator Changes}
We compare the fused encoder's inputs with the source reference before and after BWC.

\begin{figure}[h]
\centering
\includegraphics[width=\textwidth]{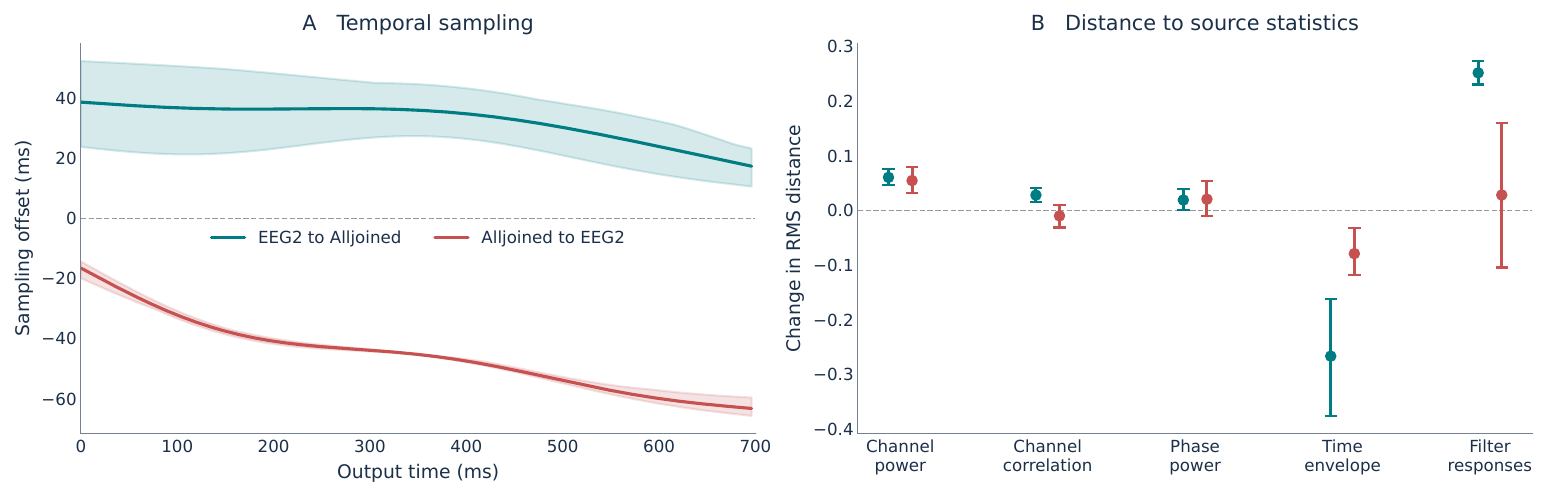}
\caption{(A) Sampling offset before reflection, $\psi_c(t)-t$: mean and
10th--90th participant percentiles. (B) Change in RMS distance from
source training statistics (corrected minus original). Bars show 95\%
intervals from 10,000 participant bootstrap draws conditional on each source fit.}
\label{fig:supp-mechanism}
\end{figure}

Sampling offsets average $+32.554$\,ms on AJ and $-45.484$\,ms on E2
(Fig.~\ref{fig:supp-mechanism}(A)). The 40\,ms bound applies to translation;
the harmonics can also shift the mean. In both directions the envelope
moves closer to the source reference while channel power moves farther
away (Fig.~\ref{fig:supp-mechanism}(B)). Filter-response distance rises on
AJ and changes little on E2. Even after envelope alignment, matching
channel covariances lowers Top-1 on both targets
(Table~\ref{tab:supp-input-controls}). A closer match in signal statistics
alone is thus a poor guide to which corrections aid retrieval.
\clearpage
\section*{Spatial Mixing and Discrimination before Matching}
\begin{figure}[!ht]
\centering
\includegraphics[width=\textwidth]{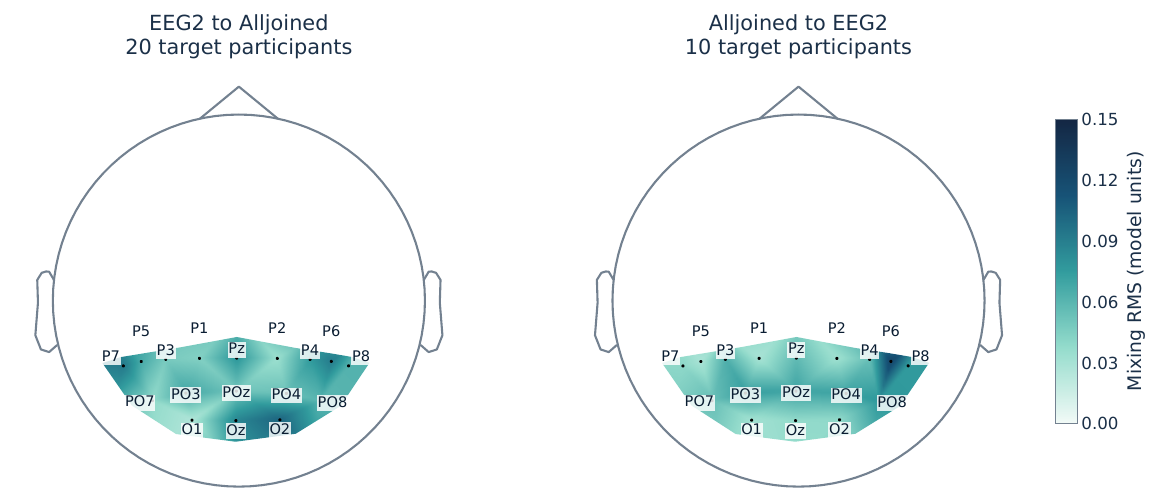}
\caption{Spatial mixing at the 17 output axes. We subtract the timing-only
waveform from the corrected waveform at the same code. For each participant
and axis we take the RMS over 200 records and 175 samples, then average
equally over participants. Linear interpolation covers the posterior
neighborhood on MNE's standard\_1020 template. The common scale measures
changes in the normalized waveforms seen by the encoder.
}
\label{fig:supp-gains}
\end{figure}

At fixed sampling coordinates, the difference between BWC and timing
alone isolates spatial mixing. Figure~\ref{fig:supp-gains} shows its
average magnitude and Fig.~\ref{fig:supp-gains-all} the variation across
participants. These maps locate the changes in the encoder input.

\begin{figure}[!ht]
\centering
\includegraphics[width=\textwidth]{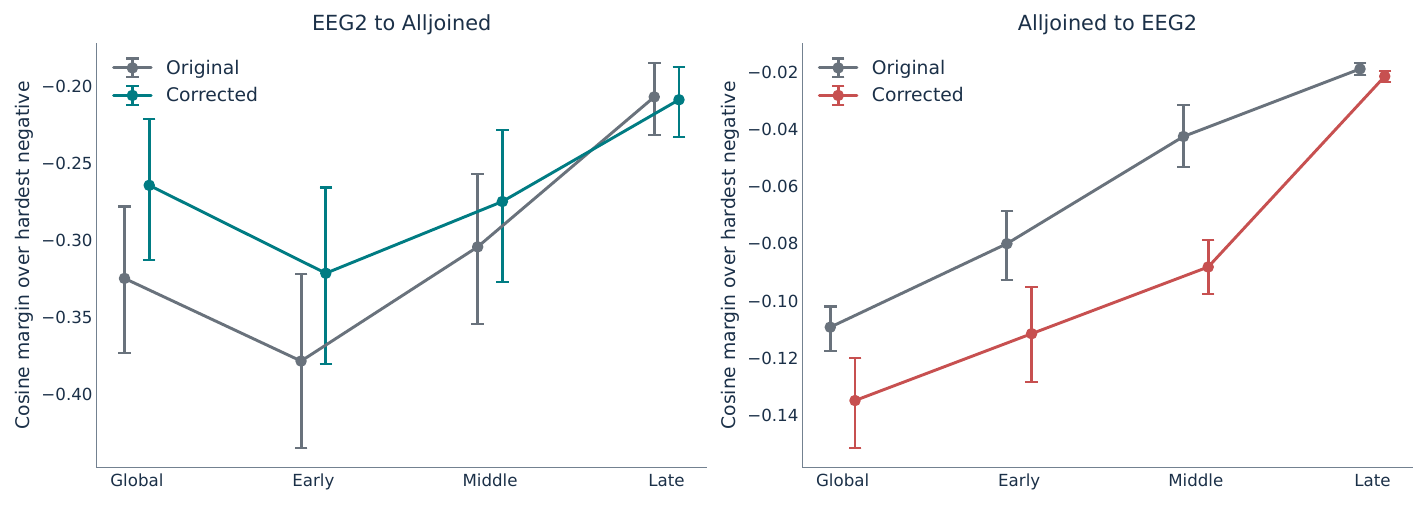}
\caption{Cosine margins before STAGE. The global view supplies retrieval
features; the three auxiliary heads are evaluated here for diagnosis.
For each query, the margin is GT cosine minus the largest non-GT cosine
over the complete 200-image gallery. Queries are averaged within each
participant, followed by equal-weight participant means.
Error bars are 95\% participant-bootstrap intervals (10,000 resamples)
conditional on each frozen source fit. GT labels are used for this
posthoc diagnostic. Each panel uses its own vertical scale.}
\label{fig:supp-margins}
\end{figure}

In Fig.~\ref{fig:supp-margins}, the global, early and middle margins on AJ increase by .0603, .0569
and .0294. The late change is $-.0018$ (95\% interval $[-.0123,.0091]$).
All four decrease on E2. After refitting statistical STAGE, the global
margin increases on both targets (Table~\ref{tab:supp-aligned-margins}).
\clearpage
\section*{Spatial Mixing Across Participants}
\begin{figure}[!ht]
\centering
\includegraphics[width=\textwidth,height=.84\textheight,keepaspectratio]{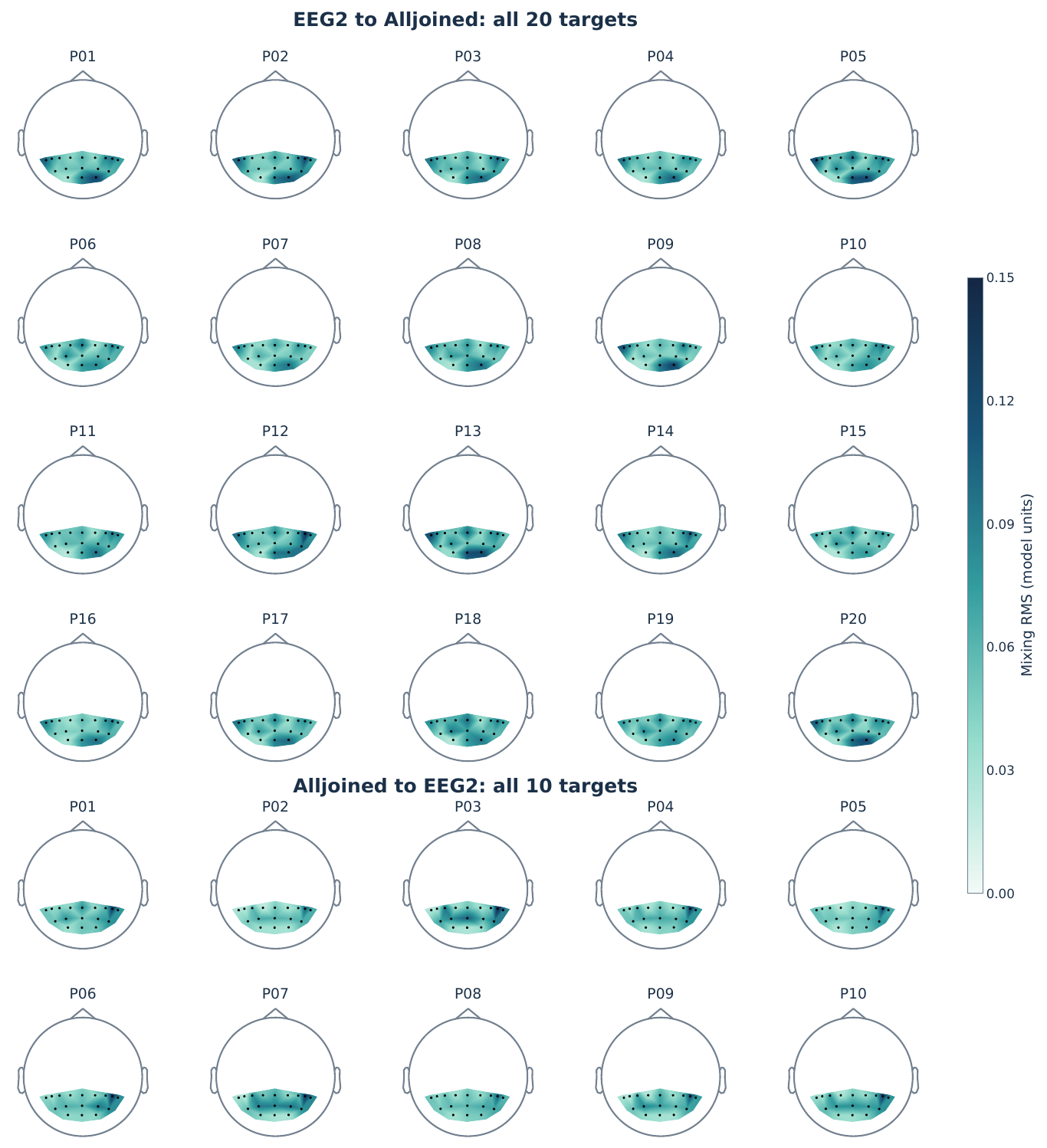}
\caption{RMS change from mixing for all 20 Alljoined targets (upper four rows)
and all 10 EEG2 targets (lower two rows), ordered by participant ID.
The same 17 template positions, posterior-only linear interpolation and
scale $[0,.15]$ in normalized model units are used throughout.
Each position shows the magnitude of the residual on one output axis
at fixed sampling coordinates.
Figure~\ref{fig:supp-gains} reports equal-participant direction means.}
\label{fig:supp-gains-all}
\end{figure}
\clearpage
\section*{Learning a Correction Shared across Images}
We retrain each estimator for six epochs on all source records
(4,980 updates on E2 and 9,960 on AJ; seed 3201).
Within each direction, we fix the source order, per-record alignment
$A_0$, encoder, prototype gallery and statistical STAGE.
We sample a 41-dimensional perturbation $\delta$ for each record,
each image set or the entire episode. To isolate sharing across sets,
we keep the same disjoint images and the same sequence of query
perturbations. In each episode, all context records receive either
the query perturbation or a single independent perturbation.

\begin{table}[h]
\centering
\small
\setlength{\tabcolsep}{3pt}
\caption{Top-1 change after retraining (variant minus BWC, percentage
points). Pointwise 95\% intervals use 50,000 paired participant bootstrap
draws. We apply Holm correction to two-sided exact sign-flip tests
separately for the first row (two tests) and the remaining rows (16 tests).}
\label{tab:supp-components}
\begin{tabular*}{\textwidth}{@{\extracolsep{\fill}}lrlrrlr@{}}
\toprule
& \multicolumn{3}{c}{E2 $\to$ AJ} & \multicolumn{3}{c}{AJ $\to$ E2}\\
\cmidrule(lr){2-4}\cmidrule(lr){5-7}
Variant & Change & 95\% interval & $p_{\rm Holm}$ & Change & 95\% interval & $p_{\rm Holm}$\\
\midrule
Independent $\delta$ per set & -5.250 & $[-7.725,-3.100]$ & $<0.0001$ & -13.450 & $[-15.950,-10.950]$ & 0.0020\\
\midrule
No batch time warp & -6.225 & $[-9.150,-3.650]$ & 0.0010 & -16.350 & $[-19.200,-13.450]$ & 0.0254\\
Constant correction & -5.800 & $[-8.575,-3.325]$ & 0.0011 & -15.950 & $[-18.800,-12.900]$ & 0.0254\\
Independent $\delta$ per record & -7.275 & $[-10.525,-4.425]$ & 0.0003 & -6.100 & $[-8.550,-3.800]$ & 0.0254\\
Overlapping images & 0.025 & $[-0.350,0.425]$ & 1.0000 & 0.200 & $[-0.050,0.500]$ & 1.0000\\
Without $\mathcal L_{\rm retain}$ & -0.500 & $[-0.850,-0.150]$ & 0.2271 & -0.200 & $[-0.600,0.100]$ & 1.0000\\
No dilation & -0.375 & $[-0.975,0.125]$ & 1.0000 & -2.200 & $[-3.850,-0.350]$ & 0.4375\\
Affine timing only & -0.050 & $[-0.700,0.600]$ & 1.0000 & -1.850 & $[-3.150,-0.650]$ & 0.2271\\
Shift and harmonics only & 0.025 & $[-0.625,0.725]$ & 1.0000 & -1.950 & $[-3.600,0.000]$ & 0.6016\\
\bottomrule
\end{tabular*}
\end{table}

With independent draws for the two sets, Top-1/Top-5 reach 11.050/27.575\% on AJ and
10.650/32.250\% on E2. Sharing the draw across sets raises these rates
to 16.300/36.150\% and 24.100/52.450\%, improving Top-1 for 17 of 20
AJ and all ten E2 participants (Table~\ref{tab:supp-components}).
Relative to independent draws per record, sharing within sets alone
adds 2.025 Top-1 points on AJ but costs 7.350 on E2. With a common
draw, image overlap changes Top-1 by $+0.025$ and $+0.200$ points.
Thus, consistency within each set alone does not explain the gains.
Sharing the distortion across sets allows query supervision to reward
a correction estimated from different images.

\section*{How Waveform Correction and Joint Matching Interact}
\begin{table}[h]
\centering
\small
\setlength{\tabcolsep}{5pt}
\caption{Each participant contributes one pooled query per gallery image (200 in total).
A: accuracy (\%) and gains in percentage points. B: paired contrasts in
percentage points and counts of positive, zero and negative participant
differences. Intervals use the exact bootstrap distribution; the main text uses 50,000 draws.}
\label{tab:supp-paired}
\begin{tabular*}{\textwidth}{@{\extracolsep{\fill}}llrrrrrr@{}}
\toprule
\multicolumn{2}{@{}l}{\textit{A. Accuracy}} & \multicolumn{3}{c}{Prototype cosine} & \multicolumn{3}{c}{Statistical STAGE}\\
\cmidrule(lr){3-5}\cmidrule(lr){6-8}
Direction & Metric & Original & Corrected & Gain & Original & Corrected & Gain\\
\midrule
E2 $\to$ AJ & Top-1 & 4.300 & 6.875 & 2.575 & 10.400 & 16.300 & 5.900\\
 & Top-5 & 15.175 & 21.625 & 6.450 & 25.825 & 36.150 & 10.325\\
AJ $\to$ E2 & Top-1 & 1.750 & 2.800 & 1.050 & 8.150 & 24.100 & 15.950\\
 & Top-5 & 9.200 & 11.850 & 2.650 & 27.000 & 52.450 & 25.450\\
\midrule
\multicolumn{2}{@{}l}{\textit{B. Paired contrasts}} & \multicolumn{3}{c}{Gain with statistical STAGE} & \multicolumn{3}{c}{Interaction: STAGE gain minus cosine gain}\\
\cmidrule(lr){3-5}\cmidrule(lr){6-8}
Direction & Metric & Gain & 95\% interval & $+/0/-$ & Difference & 95\% interval & $+/0/-$\\
\midrule
E2 $\to$ AJ & Top-1 & 5.900 & $[3.375,8.775]$ & 16/2/2 & 3.325 & $[1.125,6.000]$ & 13/3/4\\
 & Top-5 & 10.325 & $[7.550,13.175]$ & 19/0/1 & 3.875 & $[1.975,5.850]$ & 14/1/5\\
AJ $\to$ E2 & Top-1 & 15.950 & $[13.150,18.700]$ & 10/0/0 & 14.900 & $[11.800,17.900]$ & 10/0/0\\
 & Top-5 & 25.450 & $[19.600,31.050]$ & 10/0/0 & 22.800 & $[17.000,28.900]$ & 10/0/0\\
\bottomrule
\end{tabular*}
\end{table}

Both matchers receive the same embeddings in each condition.
Cosine ranks each query separately; statistical STAGE refits the
alignment and matches all 200 queries jointly. For each participant,
we subtract the BWC gain under cosine from its gain under STAGE.
For exact percentile intervals at fixed source fit, we convolve the
empirical distribution of paired contrasts $n$ times and divide by
the participant count $n$. Each hit contributes 0.5 points per person.

BWC improves independent ranking on both targets. With STAGE, it adds
236 Top-1 hits in 4,000 AJ queries and 319 in 2,000 E2 queries, with
413 and 509 additional Top-5 hits. The Top-1 gain exceeds that under
cosine by 3.325 and 14.900 points (Table~\ref{tab:supp-paired}).
The larger interaction on E2 helps explain why its retrieval gain
is substantial even though its unaligned cosine margins decrease
(Fig.~\ref{fig:supp-margins}).
\clearpage
\section*{Which Parts of the Learned Correction Affect Retrieval?}
To separate the effect of a correction at inference from what the
estimator learns during training, we hold all weights fixed and vary
the waveform transform after $A_0$ (Table~\ref{tab:supp-input-controls}).
We refit statistical STAGE on the same 200 unlabeled queries per participant.
Source references use all 165,400 EEG2 or 330,800 Alljoined training records.

Diagonal matching aligns channel variances; covariance matching uses
symmetric-square-root recoloring with 1\% isotropic shrinkage.
Energy-envelope matching selects one lag in $[-10,10]$ samples by
correlation with the source-training aggregate-energy template and uses
reflected-boundary sampling.
The source-mean control feeds the source descriptor mean to the trained
estimator at inference. The constant corrector in
Table~\ref{tab:supp-components} instead learns from that fixed input
throughout training.
We also keep only the timing or mixing coefficients, reverse the sign
of the entire code or halve its magnitude.
Identity applies only $A_0$, whereas BWC also applies all nine
batch correction coefficients.

\begin{table}[h]
\centering
\small
\setlength{\tabcolsep}{5pt}
\caption{Input transformations with the same frozen encoder and statistical STAGE.
All 20 Alljoined and 10 EEG2 targets are included. Accuracies are
participant-mean percentages.}
\label{tab:supp-input-controls}
\begin{tabular*}{\textwidth}{@{\extracolsep{\fill}}lrrrr@{}}
\toprule
& \multicolumn{2}{c}{E2 $\to$ AJ} & \multicolumn{2}{c}{AJ $\to$ E2}\\
\cmidrule(lr){2-3}\cmidrule(lr){4-5}
Input intervention & Top-1 & Top-5 & Top-1 & Top-5\\
\midrule
Identity & 10.400 & 25.825 & 8.150 & 27.000\\
Diagonal power matching & 10.300 & 26.175 & 5.800 & 18.750\\
Full covariance matching & 8.475 & 22.900 & 2.450 & 10.550\\
Energy-envelope lag matching & 15.600 & 34.450 & 20.950 & 47.850\\
Envelope plus covariance & 12.450 & 30.125 & 9.850 & 26.600\\
Source-mean descriptor & 10.275 & 25.800 & 7.900 & 26.500\\
Time only & 16.000 & 35.825 & 24.000 & 52.900\\
Mixing only & 10.275 & 25.450 & 7.850 & 26.300\\
Negated code & 1.400 & 5.625 & 1.050 & 5.650\\
Half code & 15.025 & 33.900 & 18.850 & 46.350\\
BWC & 16.300 & 36.150 & 24.100 & 52.450\\
\bottomrule
\end{tabular*}
\end{table}

With BWC's sampling coordinates fixed, removing mixing leaves Top-1
at 16.000\% on AJ and 24.000\% on E2. Mixing alone yields 10.275\%
and 7.850\%, close to the uncorrected scores. Thus the fitted model
relies primarily on resampling. Learning the timing terms without
mixing also retains most of the gain (Table~\ref{tab:capacity}),
yielding 16.000\% and 23.450\% Top-1.

\section*{How Many Queries Should Share a Correction?}
The number of records used to estimate each code can vary independently
of the number matched by STAGE (Table~\ref{tab:budget}).
\begin{table}[h]
\centering\small
\caption{Each disjoint group of $K$ queries shares one code after shuffling within participant (seed $4401+$ participant ID).}
\label{tab:budget}
\begin{tabular*}{\textwidth}{@{\extracolsep{\fill}}lrrrrr@{}}
\toprule
& & \multicolumn{2}{c}{E2 $\to$ AJ} & \multicolumn{2}{c}{AJ $\to$ E2}\\
\cmidrule(lr){3-4}\cmidrule(lr){5-6}
Records per group ($K$) & Groups & Top-1 & Top-5 & Top-1 & Top-5\\
\midrule
1 & 200 & 13.500 & 31.900 & 23.700 & 52.000\\
10 & 20 & 15.825 & 35.775 & 24.200 & 52.450\\
25 & 8 & 16.050 & 36.050 & 24.250 & 52.150\\
50 & 4 & 16.425 & 36.125 & 24.400 & 52.250\\
100 & 2 & 16.225 & 36.075 & 24.250 & 52.400\\
200 & 1 & 16.300 & 36.150 & 24.100 & 52.450\\
\bottomrule
\end{tabular*}
\end{table}

STAGE matches all 200 corrected queries in their original order.
Intervals use the exact paired bootstrap of Table~\ref{tab:supp-paired}.
Moving from $K=1$ to $K=200$ raises Top-1 by 2.800 points
on AJ ($[1.275,4.375]$, 15 gains and five losses) and 0.400 on
E2 ($[-0.400,1.400]$, four gains, three ties and three losses).
Top-5 gains are 4.250 ($[2.425,6.200]$) and 0.450
($[-0.300,1.150]$) points, respectively.
Top-1 peaks at $K=50$ on both targets. On AJ, groups of ten already
recover 2.325 of the 2.800 Top-1 points gained with the full batch.
Most of the benefit comes from averaging across images, with smaller
changes as the group grows.
\clearpage
\section*{Separating the Correction Context from the Queries}
\paragraph*{Different sessions, same images}
For each of 30 participants, we hold out one of four sessions at a time
and average its repetitions into 200 single-session queries. We compare
$A_0$ alone with BWC estimated from these queries or from the other three
sessions (Table~\ref{tab:supp-session}). The latter context contains
separate recordings of the same images, averaged by repetition count
before applying $A_0$. It therefore includes more repetitions. Statistical
STAGE always matches the 200 queries jointly to the full gallery. We
average the four folds within each participant and then across participants.

\begin{table}[!ht]
\centering
\small
\setlength{\tabcolsep}{5pt}
\caption{Cross-session reuse on all 20 Alljoined and 10 EEG2 targets. Four held-session folds are averaged within participant. Top-1 and Top-5 are percentages.}
\label{tab:supp-session}
\begin{tabular*}{\textwidth}{@{\extracolsep{\fill}}lrrrr@{}}
\toprule
& \multicolumn{2}{c}{E2 $\to$ AJ} & \multicolumn{2}{c}{AJ $\to$ E2}\\
\cmidrule(lr){2-3}\cmidrule(lr){4-5}
Correction context & Top-1 & Top-5 & Top-1 & Top-5\\
\midrule
No correction & 4.7625 & 14.4188 & 5.1500 & 19.2875\\
Own query session & 7.7063 & 21.5750 & 15.8750 & 41.1000\\
Other three sessions & 7.8688 & 21.6063 & 15.9625 & 41.4750\\
\bottomrule
\end{tabular*}
\end{table}

\begin{table}[!ht]
\centering
\small
\setlength{\tabcolsep}{5pt}
\caption{Paired session contrasts in percentage points. All intervals are conditional 95\% paired-participant bootstrap intervals.}
\label{tab:supp-session-contrasts}
\begin{tabular*}{\textwidth}{@{\extracolsep{\fill}}llrlrl@{}}
\toprule
& & \multicolumn{2}{c}{E2 $\to$ AJ} & \multicolumn{2}{c}{AJ $\to$ E2}\\
\cmidrule(lr){3-4}\cmidrule(lr){5-6}
Contrast & Metric & Change & 95\% interval & Change & 95\% interval\\
\midrule
Other $-$ identity & Top-1 & 3.1063 & $[2.1250,4.2250]$ & 10.8125 & $[8.9875,12.5500]$\\
 & Top-5 & 7.1875 & $[5.3500,9.0938]$ & 22.1875 & $[18.6875,25.4378]$\\
\addlinespace
Own $-$ identity & Top-1 & 2.9438 & $[2.0063,3.9438]$ & 10.7250 & $[8.8125,12.5875]$\\
 & Top-5 & 7.1563 & $[5.2625,9.0688]$ & 21.8125 & $[18.3872,25.0125]$\\
\addlinespace
Other $-$ own & Top-1 & 0.1625 & $[-0.1563,0.5188]$ & 0.0875 & $[-0.1625,0.3625]$\\
 & Top-5 & 0.0313 & $[-0.4000,0.4377]$ & 0.3750 & $[0.1000,0.6375]$\\
\bottomrule
\end{tabular*}
\end{table}

Compared with $A_0$ alone, a correction from the other sessions improves
Top-1 for 18 of 20 AJ participants and all ten E2 participants. Against
the query session's own correction, both Top-1 intervals include zero
(Table~\ref{tab:supp-session-contrasts}; 10,000 paired participant
bootstrap draws, seed 52052). A correction can thus transfer between
recordings even when the estimator never sees the query session.

\paragraph*{Different images, pooled sessions}
We split the pooled queries into equal
halves using three partitions per participant. With
each half supplying its own correction, Top-1 is 16.275\% on AJ and
24.133\% on E2. Exchanging the contexts gives 16.192\% and 24.050\%,
gains of 5.792 and 15.900 points over no correction. The paired
intervals for exchanged minus own context include zero in both directions.
These comparisons separate recording sessions and image content in
turn. We next vary both together while fixing the number of image means.
\section*{Does Correction Transfer across Both Sessions and Images?}
Unlike the pooled queries in the main task, each query here comes from
one session. We split its 200 images into two halves with three fixed
permutations (seeds 55055--55057). For each half, BWC uses the same
or the other 100 images from session $h$ or its cyclic neighbor
$(h+1)\bmod4$. The first letter in Table~\ref{tab:supp-factorial-means}
denotes the session and the second the image set (S: same, O: other).
In O/O the two sets share neither recordings nor images. All four
contexts contain 100 image means, although trial counts and recording
durations can vary. Identity retains $A_0$ alone. The source model,
17 axes and preprocessing stay fixed, and statistical STAGE matches
the two corrected halves jointly.

For each participant, we average accuracy over four sessions and three
image splits for each correction condition. Identity uses the same four
sessions without splitting. We weight participants equally.
Intervals use 10,000 paired-participant bootstrap resamples (seed 55055),
conditional on the fixed source fits.
The interaction is $(\mathrm{O/O}-\mathrm{O/S})
-(\mathrm{S/O}-\mathrm{S/S})$.

Tables~\ref{tab:supp-factorial-top1} and~\ref{tab:supp-factorial-secondary}
report the paired contrasts for both rank cutoffs.
\clearpage
\begin{table}[!ht]
\centering
\small
\setlength{\tabcolsep}{5pt}
\caption{Joint session/image context reuse. S/O denote same/other relative to each query half, first for session and then for image identities. Every learned state uses 100 image means from one session; identity bypasses the adapter. Top-1/Top-5 are percentages.}
\label{tab:supp-factorial-means}
\begin{tabular*}{\textwidth}{@{\extracolsep{\fill}}lrrrr@{}}
\toprule
& \multicolumn{2}{c}{E2 $\to$ AJ} & \multicolumn{2}{c}{AJ $\to$ E2}\\
\cmidrule(lr){2-3}\cmidrule(lr){4-5}
Context & Top-1 & Top-5 & Top-1 & Top-5\\
\midrule
Identity & 4.7625 & 14.4188 & 5.1500 & 19.2875\\
S/S & 7.7438 & 21.4688 & 15.8542 & 41.1000\\
S/O & 7.7646 & 21.5354 & 15.8708 & 41.0708\\
O/S & 7.6750 & 21.1375 & 15.7583 & 41.0333\\
O/O & 7.6667 & 21.1458 & 15.7167 & 41.0333\\
\bottomrule
\end{tabular*}
\end{table}

\begin{table}[!ht]
\centering
\small
\setlength{\tabcolsep}{5pt}
\caption{Complete paired Top-1 contrasts and interaction. Accuracy changes are percentage points. Intervals are conditional 95\% paired-participant bootstrap intervals.}
\label{tab:supp-factorial-top1}
\begin{tabular*}{\textwidth}{@{\extracolsep{\fill}}llrlrl@{}}
\toprule
& & \multicolumn{2}{c}{E2 $\to$ AJ} & \multicolumn{2}{c}{AJ $\to$ E2}\\
\cmidrule(lr){3-4}\cmidrule(lr){5-6}
Contrast & Metric & Change & 95\% interval & Change & 95\% interval\\
\midrule
O/O $-$ Identity & Top-1 & 2.9042 & $[1.8688,4.0646]$ & 10.5667 & $[8.6416,12.4833]$\\
\addlinespace
O/O $-$ S/S & Top-1 & -0.0771 & $[-0.3875,0.2792]$ & -0.1375 & $[-0.2875,0.0292]$\\
\addlinespace
O/O $-$ S/O & Top-1 & -0.0979 & $[-0.4584,0.3208]$ & -0.1542 & $[-0.3375,0.0250]$\\
\addlinespace
O/O $-$ O/S & Top-1 & -0.0083 & $[-0.1146,0.0875]$ & -0.0417 & $[-0.1042,0.0250]$\\
\addlinespace
S/O $-$ S/S & Top-1 & 0.0208 & $[-0.0771,0.1229]$ & 0.0167 & $[-0.0500,0.0792]$\\
\addlinespace
O/S $-$ S/S & Top-1 & -0.0688 & $[-0.4000,0.2792]$ & -0.0958 & $[-0.2750,0.0875]$\\
\addlinespace
Interaction & Top-1 & -0.0292 & $[-0.1750,0.1125]$ & -0.0583 & $[-0.1667,0.0542]$\\
\bottomrule
\end{tabular*}
\end{table}

\begin{table}[!ht]
\centering
\small
\setlength{\tabcolsep}{5pt}
\caption{Paired Top-5 contrasts and interaction in percentage points. Intervals are conditional 95\% paired-participant bootstrap intervals.}
\label{tab:supp-factorial-secondary}
\begin{tabular*}{\textwidth}{@{\extracolsep{\fill}}llrlrl@{}}
\toprule
& & \multicolumn{2}{c}{E2 $\to$ AJ} & \multicolumn{2}{c}{AJ $\to$ E2}\\
\cmidrule(lr){3-4}\cmidrule(lr){5-6}
Contrast & Metric & Change & 95\% interval & Change & 95\% interval\\
\midrule
O/O $-$ Identity & Top-5 & 6.7271 & $[4.8916,8.5501]$ & 21.7458 & $[18.2124,24.9751]$\\
\addlinespace
O/O $-$ S/S & Top-5 & -0.3229 & $[-0.7667,0.1083]$ & -0.0667 & $[-0.2833,0.1458]$\\
\addlinespace
O/O $-$ S/O & Top-5 & -0.3896 & $[-0.7896,0.0125]$ & -0.0375 & $[-0.1958,0.1168]$\\
\addlinespace
O/O $-$ O/S & Top-5 & 0.0083 & $[-0.0938,0.1042]$ & 0.0000 & $[-0.0667,0.0792]$\\
\addlinespace
S/O $-$ S/S & Top-5 & 0.0667 & $[-0.0938,0.2208]$ & -0.0292 & $[-0.1042,0.0500]$\\
\addlinespace
O/S $-$ S/S & Top-5 & -0.3313 & $[-0.7646,0.0875]$ & -0.0667 & $[-0.2750,0.1250]$\\
\addlinespace
Interaction & Top-5 & -0.0583 & $[-0.2292,0.1083]$ & 0.0292 & $[-0.0417,0.1125]$\\
\bottomrule
\end{tabular*}
\end{table}

\section*{Reusing the Correction across Sessions and Images}
Relative to identity, O/O raises Top-1 by 2.9042 points on AJ and
10.5667 on E2, benefiting 18 of 20 and all ten participants, respectively.
Relative to S/S, the changes are $-.0771$ and $-.1375$ points, with
both intervals spanning zero. The distinction between training and
inference is important here. Sharing a perturbation during training
gives BWC a reason to use the context (Table~\ref{tab:supp-components}).
At inference, the correction remains useful when the context contains
neither the current session nor the queried images. Only BWC uses
the separate context; STAGE still matches all 200 queries jointly.
\clearpage
\begin{figure}[!ht]
\centering
\includegraphics[width=\textwidth]{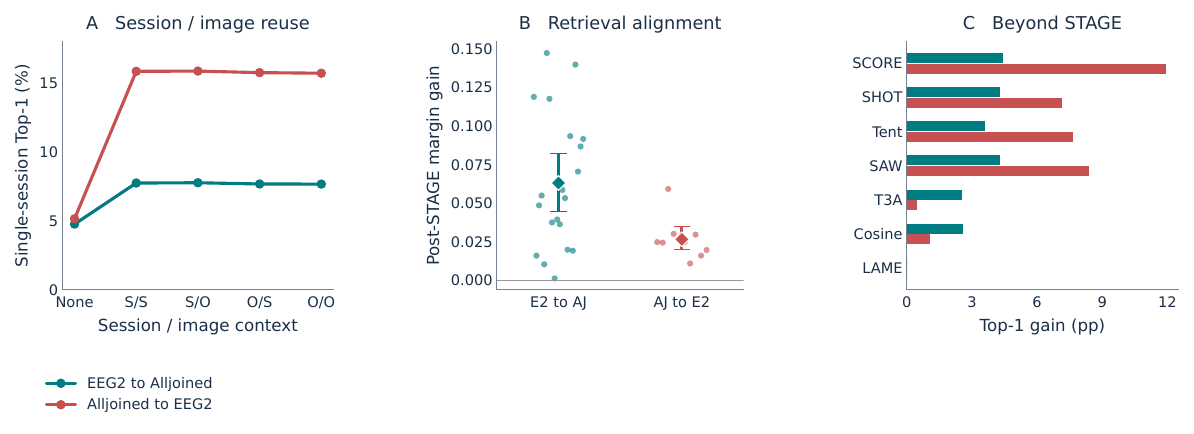}
\caption{(A) Single-session Top-1. On pooled queries: (B) changes in
cosine margin after STAGE with 95\% participant-bootstrap intervals
and (C) Top-1 gains by matcher. We refit each matcher separately with
and without BWC. SAW is SATTC whitening; Tent and SHOT update feature
normalization for 40 steps.}
\label{fig:supp-mechanism-complete}
\end{figure}

Figure~\ref{fig:supp-mechanism-complete}(A) varies where BWC estimates
its correction. On pooled queries, the margin over the closest rival
increases after STAGE for all participants (B). Six of seven other
matchers gain Top-1 on both targets (C), including SCORE ($+4.425$
and $+11.950$ points) and SAW ($+4.275$ and $+8.400$). All seven gain
Top-5; LAME rises from 13.775\% to 19.475\% on AJ and 8.150\% to
10.600\% on E2 while its Top-1 stays at chance.
\section*{Global Distances and Local Competition}
Before matching we correlate EEG and prototype representational
dissimilarity matrices (RDMs) using cosine distances. After fitting
STAGE we measure the correct prototype's cosine margin in the aligned
tangent space. Tables~\ref{tab:supp-rdm} and~\ref{tab:supp-aligned-margins}
average first within participants and then across them. Intervals use
10,000 paired participant bootstrap draws (seed 52052) at fixed source fit.

\begin{table}[!ht]
\centering
\small
\setlength{\tabcolsep}{5pt}
\caption{Spearman correlation between the EEG and prototype dissimilarity matrices before matching. Each participant contributes all 19,900 image pairs.}
\label{tab:supp-rdm}
\begin{tabular*}{\textwidth}{@{\extracolsep{\fill}}llrrrl@{}}
\toprule
Direction & View & Original & Corrected & Change & 95\% interval\\
\midrule
E2 $\to$ AJ & Global & 0.375963 & 0.386264 & 0.010301 & $[-0.002857,0.024124]$\\
 & Early & 0.374547 & 0.384568 & 0.010020 & $[-0.000989,0.021202]$\\
 & Middle & 0.376875 & 0.385161 & 0.008286 & $[-0.002255,0.019333]$\\
 & Late & 0.307238 & 0.282683 & -0.024555 & $[-0.034792,-0.014139]$\\
\addlinespace
AJ $\to$ E2 & Global & 0.593000 & 0.587288 & -0.005712 & $[-0.026546,0.012199]$\\
 & Early & 0.432129 & 0.425556 & -0.006572 & $[-0.032286,0.016536]$\\
 & Middle & 0.469052 & 0.569228 & 0.100176 & $[0.073514,0.129123]$\\
 & Late & 0.349604 & 0.441874 & 0.092270 & $[0.079062,0.102845]$\\
\bottomrule
\end{tabular*}
\end{table}

\begin{table}[!ht]
\centering
\small
\setlength{\tabcolsep}{5pt}
\caption{Nine-output BWC: post-STAGE tangent-space cosine margins. We subtract the hardest or mean negative cosine over all 199 alternatives from the correct-image cosine. Each condition refits statistical STAGE.}
\label{tab:supp-aligned-margins}
\begin{tabular*}{\textwidth}{@{\extracolsep{\fill}}llrrrl@{}}
\toprule
Direction & Negative reference & Original & Corrected & Change & 95\% interval\\
\midrule
E2 $\to$ AJ & Hardest & -0.264954 & -0.201905 & 0.063049 & $[0.044585,0.082196]$\\
 & Mean & 0.282430 & 0.351331 & 0.068901 & $[0.047911,0.090571]$\\
\addlinespace
AJ $\to$ E2 & Hardest & -0.061930 & -0.035313 & 0.026618 & $[0.020242,0.034979]$\\
 & Mean & 0.144294 & 0.176816 & 0.032522 & $[0.023712,0.043592]$\\
\bottomrule
\end{tabular*}
\end{table}

The intervals for changes in global RDM correlation include zero in
both directions, and late-window correlations move in opposite
directions. Yet after STAGE the correct
prototype closes the gap to its strongest rival by .0630 on AJ and
.0266 on E2, although the rival still leads on average. The distinction
matters for ranking: a query can overtake a close competitor without
appreciably changing the ordering of all 19,900 image pairs.
\clearpage
\section*{How Much of the Correction Transfers across Participants?}
The batch mean in Sec.~2.2 retains both dataset and participant
offsets. To ask how much retrieval depends on matching the code to
the individual, we exchange codes within each target dataset. We keep
the recipient's 200 records and encoder fixed and refit statistical
STAGE for each assignment. In the main task, BWC uses only the
recipient's own EEG.

\begin{table}[!ht]
\centering\small
\caption{Retrieval accuracy (\%) by source of the correction. We either
apply each other participant's code separately and average accuracies,
or average their codes first and apply the resulting correction once.}
\label{tab:participant-codes}
\begin{tabular*}{\textwidth}{@{\extracolsep{\fill}}lrrrr@{}}
\toprule
& \multicolumn{2}{c}{E2 $\to$ AJ} & \multicolumn{2}{c}{AJ $\to$ E2}\\
\cmidrule(lr){2-3}\cmidrule(lr){4-5}
Correction & Top-1 & Top-5 & Top-1 & Top-5\\
\midrule
None beyond $A_0$ & 10.400 & 25.825 & 8.150 & 27.000\\
Mean source descriptor & 10.275 & 25.800 & 7.900 & 26.500\\
Other participants, separate codes & 15.747 & 35.657 & 24.078 & 52.722\\
Other participants, mean code & 16.475 & 37.150 & 24.100 & 52.700\\
Participant's own code & 16.300 & 36.150 & 24.100 & 52.450\\
\bottomrule
\end{tabular*}
\end{table}

Using one's own code instead of averaging accuracies over individual
peers' codes improves Top-1 for 15 of 20 AJ participants ($+0.553$
points on average) and three of ten E2 participants ($+0.022$).
We compare own-code accuracy with 100,000 random one-to-one assignments
of codes, allowing fixed points. The upper-tail permutation tests give
Holm-adjusted $p=.128$ and $.533$ across directions.

Averaging the other participants' codes \emph{before} correction gives
16.475\% and 24.100\% Top-1, compared with 16.300\% and 24.100\% for
one's own code (Table~\ref{tab:participant-codes}). In contrast, the
source mean descriptor yields little change from $A_0$ alone.
The useful component of the correction thus transfers within each
target cohort and can be estimated from a single participant.

\section*{Gallery Coverage with Repeated Queries}
The main task has one pooled query per gallery image, matching the
uniform candidate weights in statistical STAGE. Does BWC still help
when several queries share a target and some candidates have no query?
We keep 200 queries and 200 candidates but vary the number of distinct
images in the batch (Table~\ref{tab:query-coverage}). At full coverage,
each image appears once. At 150 images, 100 appear once and 50 twice.
At 100 images, each represented image appears twice.

\paragraph*{Exact copies of pooled responses}
To vary image frequency while holding each image's EEG fixed, we
shuffle the pooled queries and replace 50 or 100 records with copies
of a disjoint group of equal size. Reversing the replacement gives a
complementary batch, so each record appears twice across the pair.
We average over both batches and three permutations per participant.

\paragraph*{Repeated presentations across sessions}
To allow the response to vary between presentations, we average trials
for each image within a single session. Each batch contains 100 queries
from each of two sessions of the same participant. When an image appears
twice, each session contributes one response. We match session pairs
and the distribution of trial counts per query within each session
across coverage levels. We average two complementary batches for each
of the six session pairs per participant.

In both settings, we apply $A_0$ to each record and compare three
choices: no further correction, a single shift estimated from the
source energy envelope within $\pm10$ samples
(Table~\ref{tab:supp-temporal-stress}), and the frozen nine-coefficient
BWC. We estimate the correction and refit statistical STAGE separately
for each unlabeled batch, then average participant results equally
within AJ ($n=20$) and E2 ($n=10$). Each setting has its own
200-image reference with the same trial averaging as its reduced-coverage
batches.

\clearpage
\begin{table}[!ht]
\centering\small
\caption{Retrieval accuracy (\%) by number of distinct images in 200
queries. Repeated images have identical pooled waveforms (left) or
distinct responses from two sessions (right). The lower panel reports
paired Top-1 gains in percentage points for the latter setting, with
pointwise 95\% intervals from 50,000 participant bootstrap samples at
fixed source fits.}
\label{tab:query-coverage}
\begin{tabular*}{\textwidth}{@{\extracolsep{\fill}}llrrrrrrrr@{}}
\toprule
& & \multicolumn{4}{c}{\textbf{Pooled responses}} & \multicolumn{4}{c}{\textbf{Single-session responses}}\\
\cmidrule(lr){3-6}\cmidrule(lr){7-10}
& & \multicolumn{2}{c}{E2 $\to$ AJ} & \multicolumn{2}{c}{AJ $\to$ E2} & \multicolumn{2}{c}{E2 $\to$ AJ} & \multicolumn{2}{c}{AJ $\to$ E2}\\
\cmidrule(lr){3-4}\cmidrule(lr){5-6}\cmidrule(lr){7-8}\cmidrule(lr){9-10}
Images & Correction & Top-1 & Top-5 & Top-1 & Top-5 & Top-1 & Top-5 & Top-1 & Top-5\\
\midrule
200 & None beyond $A_0$ & 10.400 & 25.825 & 8.150 & 27.000 & 4.363 & 13.848 & 5.017 & 18.608\\
 & Narrow lag & 15.600 & 34.450 & 20.950 & 47.850 & 7.063 & 19.502 & 13.283 & 35.867\\
 & BWC & 16.300 & 36.150 & 24.100 & 52.450 & 7.215 & 20.548 & 14.658 & 39.354\\
\midrule
150 & None beyond $A_0$ & 9.708 & 24.892 & 8.650 & 26.367 & 4.192 & 13.513 & 4.850 & 17.925\\
 & Narrow lag & 14.600 & 33.492 & 19.950 & 46.533 & 6.754 & 19.173 & 12.450 & 34.592\\
 & BWC & 15.029 & 35.283 & 21.867 & 50.883 & 6.948 & 20.069 & 13.733 & 38.067\\
\midrule
100 & None beyond $A_0$ & 8.933 & 23.650 & 7.883 & 25.300 & 3.998 & 13.246 & 4.754 & 17.375\\
 & Narrow lag & 13.250 & 32.400 & 19.433 & 44.433 & 6.250 & 18.644 & 11.608 & 33.496\\
 & BWC & 14.017 & 34.242 & 21.550 & 49.133 & 6.579 & 19.483 & 12.750 & 36.958\\
\bottomrule
\end{tabular*}
\par\medskip
\begin{tabular*}{\textwidth}{@{\extracolsep{\fill}}llrr@{}}
\toprule
\multicolumn{4}{@{}l}{\textbf{Paired Top-1 gains from BWC with single-session responses}}\\
Transfer & Images & Over $A_0$ alone & Over narrow lag\\
\midrule
E2 $\to$ AJ & 200 & $+2.852\ [1.892,3.973]$ & $+0.152\ [-0.213,0.619]$\\
 & 150 & $+2.756\ [1.821,3.792]$ & $+0.194\ [-0.144,0.623]$\\
 & 100 & $+2.581\ [1.852,3.331]$ & $+0.329\ [0.019,0.738]$\\
\midrule
AJ $\to$ E2 & 200 & $+9.642\ [8.042,11.175]$ & $+1.375\ [0.213,3.142]$\\
 & 150 & $+8.883\ [7.513,10.358]$ & $+1.283\ [0.167,3.054]$\\
 & 100 & $+7.996\ [6.758,9.217]$ & $+1.142\ [0.142,2.704]$\\
\bottomrule
\end{tabular*}
\end{table}

\paragraph*{Exact copies}
At half coverage, BWC improves Top-1 over uncorrected STAGE
for 19 of 20 AJ participants and all ten E2 participants
(Table~\ref{tab:query-coverage}). Mean gains are $5.083$ points on AJ
($95\%$ CI $[3.375,7.000]$, $p<.001$) and $13.667$ on E2
($[11.533,15.667]$, $p=.006$). Differences from narrow lag are
$+0.767$ and $+2.117$ points, respectively (both $p=.263$).
We use two-sided exact paired sign flips with Holm correction across
these four contrasts and 50,000 paired participant bootstrap draws
at fixed source fits.

\paragraph*{Cross-session repeats}
At half coverage, BWC improves Top-1 over narrow lag by 0.329 points
on AJ and 1.142 on E2. On AJ the
intervals for this contrast span zero at 150 and 200 images.
Reducing coverage from 200 to 100 images lowers Top-1 with BWC by
0.635 points on AJ and 1.908 on E2. The shared correction therefore
remains useful when multiple responses compete for the same candidate,
although retrieval accuracy still depends on how much of the gallery
the batch represents.

\paragraph*{Independent ranking after batch correction}
With the original 200 distinct queries, we also rank prototypes by cosine
similarity without STAGE. BWC raises Top-1 from 4.300\%
to 6.875\% on AJ and from 1.750\% to 2.800\% on E2. Narrow lag gives
6.875\% and 1.450\%, respectively. BWC thus improves ranking without
joint assignment, while statistical STAGE increases the size of the
gain (Table~\ref{tab:supp-paired}).
\clearpage
\section*{How Much Flexibility Does the Corrector Need?}
Does a more flexible time map help because the model learns to use
it during training, or because it can stretch the response at test
time? We first retrain BWC with different sets of coefficients,
then vary dilation alone in each fitted model. Both comparisons
keep $A_0$, the encoder and the ten-sample shift bound fixed.
We refit statistical STAGE on the same 200 pooled queries.

\begin{table}[h]
\centering\small
\renewcommand{\arraystretch}{1.25}
\caption{Accuracy (\%) after retraining each corrector. The widest
model adds 17 gains and 15 filter terms to the four mixing coefficients.}
\label{tab:capacity}
\begin{tabular*}{\textwidth}{@{\extracolsep{\fill}}lrcrrrr@{}}
\toprule
& & & \multicolumn{2}{c}{E2 $\to$ AJ} & \multicolumn{2}{c}{AJ $\to$ E2}\\
\cmidrule(lr){4-5}\cmidrule(lr){6-7}
Correction & Temporal & Channel & Top-1 & Top-5 & Top-1 & Top-5\\
\midrule
Translation & 1 & 0 & 15.850 & 36.250 & 22.400 & 51.850\\
Translation and dilation & 2 & 0 & 16.250 & 36.275 & 22.250 & 51.450\\
Translation and three harmonics & 4 & 0 & 16.325 & 36.600 & 22.150 & 50.950\\
All timing terms & 5 & 0 & 16.000 & 36.175 & 23.450 & 52.800\\
\midrule
Affine timing & 2 & 4 & 15.900 & 36.175 & 22.200 & 51.100\\
Affine plus one harmonic & 3 & 2 & 15.975 & 35.900 & 22.900 & 52.400\\
Affine plus one harmonic & 3 & 4 & 16.225 & 35.925 & 23.700 & 53.000\\
Without dilation & 4 & 4 & 15.925 & 36.350 & 21.900 & 50.450\\
BWC & 5 & 4 & 16.300 & 36.150 & 24.100 & 52.450\\
All perturbation terms & 5 & 36 & 15.925 & 35.125 & 22.800 & 51.500\\
\bottomrule
\end{tabular*}
\end{table}

\paragraph*{Source retraining}
In Table~\ref{tab:capacity}, BWC gains 0.300 and 0.375 Top-1 points over timing alone and all
41 terms on AJ (both Holm $p=.488$), and 0.650 and 1.300 on E2
(both $.281$). With four mixing terms, the first harmonic adds 1.500
points on E2 and the next two add 0.400 together. E2 Top-5 peaks at
53.000\% with one harmonic. For the three variants with mixing and two
or three timing terms, all six paired Top-1 sign-flip tests against BWC
give Holm-adjusted $p\geq .070$. The largest step on E2 comes
from allowing a smooth local deviation from affine timing.

\begin{table}[h]
\centering\small
\renewcommand{\arraystretch}{1.25}
\caption{Accuracy (\%) when only dilation changes at inference.
Zero fixes the scale at one; Half halves the predicted log scale.
The last two rows replace the indicated descriptors with source
means only when estimating dilation.}
\label{tab:scale}
\begin{tabular*}{\textwidth}{@{\extracolsep{\fill}}llrrrr@{}}
\toprule
& & \multicolumn{2}{c}{E2 $\to$ AJ} & \multicolumn{2}{c}{AJ $\to$ E2}\\
\cmidrule(lr){3-4}\cmidrule(lr){5-6}
Estimator & Log-scale intervention & Top-1 & Top-5 & Top-1 & Top-5\\
\midrule
Shift & Copy affine dilation & 15.850 & 35.825 & 22.250 & 51.450\\
Affine & Zero & 16.275 & 36.975 & 22.350 & 51.950\\
Affine & Half & 16.325 & 36.775 & 22.750 & 51.950\\
Affine & Unchanged & 16.250 & 36.275 & 22.250 & 51.450\\
All timing terms & Zero & 16.125 & 36.600 & 22.550 & 51.000\\
BWC & Zero & 15.725 & 35.950 & 21.900 & 50.400\\
\midrule
Affine & Replace filter statistics & 16.275 & 36.075 & 22.300 & 52.050\\
Affine & Replace envelope statistics & 16.350 & 37.100 & 22.000 & 51.550\\
\bottomrule
\end{tabular*}
\end{table}

\paragraph*{Dilation}
At inference, disabling dilation in BWC (Table~\ref{tab:scale})
changes Top-1 by $-0.575$ points on AJ
($[-1.225,0.100]$) and $-2.200$ on E2 ($[-3.800,-0.400]$).
In the affine estimator the corresponding changes are $+0.025$ and
$+0.100$. The same change in scale therefore has different effects
depending on which other timing terms the estimator learned.
Unlike retraining without dilation (Table~\ref{tab:supp-components}),
this comparison keeps the predicted shift and local warps fixed.
\clearpage
\section*{Energy Alignment under Temporal Perturbations}
Can a closer match to the source energy envelope protect retrieval
against changes in timing? We first vary the search range on the
original queries, then introduce controlled distortions of the same
waveforms.

\paragraph*{Envelope alignment}
For each participant, we average squared EEG over 200 queries and 17
channels at each time point. We choose a single time map for the batch
by maximizing the correlation of its resampled energy envelope with
the source training envelope. The narrow lag searches integer offsets in $[-10,10]$
samples. The wide lag searches $[-25,25]$ in increments of 0.25 samples.
The affine search crosses those offsets $b$ with nine equally spaced
values of $a$ in $[-1,1]$, sampling at $(t-87)\exp(.08a)+87+b$.

\paragraph*{Choice of search range}
The narrow lag hits a search boundary for 13 of 20 AJ and 8 of 10 E2
participants on the original queries. On E2, the wider affine search
chooses offsets of 13.5 to 24.75 samples, but accuracy falls to 0.050\%.
The wider range allows the search to match different peaks, even when
the corresponding EEG features become less useful for retrieval.

\paragraph*{Perturbations from the training family}
We apply six perturbations after $A_0$ (Table~\ref{tab:supp-temporal-stress}), with reflected linear
sampling. The two offsets are $\pm4.2$ samples, the two dilations have
slopes $\exp(\pm.056)$ around sample 87, and the local warps use the
three sine coefficients $\pm(.7,-.7,.7)$ in the main paper's timing
operator. We refit statistical STAGE on all 200 queries per participant
in each condition.

\begin{table}[h]
\centering
\small
\setlength{\tabcolsep}{3pt}
\renewcommand{\arraystretch}{1.25}
\caption{Top-1 (\%) on original and perturbed queries. None keeps
$A_0$ alone. Narrow, wide and affine use the envelope objective.
Learned uses the nine-coefficient BWC.
Means over perturbations exclude the original queries.}
\label{tab:supp-temporal-stress}
\begin{tabular*}{\textwidth}{@{\extracolsep{\fill}}lrrrrrrrrrr@{}}
\toprule
&\multicolumn{5}{c}{E2 $\to$ AJ}&\multicolumn{5}{c}{AJ $\to$ E2}\\
\cmidrule(lr){2-6}\cmidrule(lr){7-11}
Perturbation & None & Narrow & Wide & Affine & Learned & None & Narrow & Wide & Affine & Learned\\
\midrule
Original & 10.400 & 15.600 & 14.650 & 15.300 & 16.300 & 8.150 & 20.950 & 0.050 & 0.050 & 24.100\\
Offset $+$ & 14.475 & 15.825 & 14.925 & 15.250 & 15.050 & 3.200 & 3.650 & 1.600 & 1.400 & 20.900\\
Offset $-$ & 5.575 & 13.900 & 14.325 & 15.500 & 15.025 & 17.500 & 21.650 & 0.050 & 0.100 & 22.300\\
Dilation $+$ & 7.550 & 15.100 & 15.325 & 15.675 & 15.950 & 12.100 & 9.500 & 0.050 & 0.050 & 22.150\\
Dilation $-$ & 12.725 & 14.825 & 13.700 & 15.350 & 15.575 & 5.400 & 19.550 & 0.000 & 3.850 & 22.400\\
Local $+$ & 10.875 & 15.775 & 14.700 & 15.125 & 16.100 & 7.450 & 20.900 & 0.000 & 1.800 & 24.050\\
Local $-$ & 9.550 & 15.525 & 14.800 & 15.250 & 16.000 & 10.050 & 21.050 & 0.050 & 0.050 & 23.850\\
\midrule
Mean & 10.125 & 15.158 & 14.629 & 15.358 & 15.617 & 9.283 & 16.050 & 0.292 & 1.208 & 22.608\\
\bottomrule
\end{tabular*}
\end{table}

\paragraph*{Absolute accuracy versus change from the original queries}
For each participant we subtract each method's original Top-1 from its
six-perturbation mean, then compare this change across methods.
Relative to narrow lag, learned correction changes by $-.242$ points
on AJ ($[-.983,.475]$) and $+3.408$ on E2 ($[1.500,5.225]$).
Relative to the affine search the contrasts are $-.742$ ($[-1.413,-.113]$)
and $-2.650$ ($[-3.875,-1.508]$), respectively. Intervals are paired
95\% participant-bootstrap intervals conditional on the source fits.
On E2 the affine search starts at .050\%, leaving little room to decline.
Its mean accuracy under perturbation is 1.208\%, compared with 22.608\%
for BWC. Against narrow lag, BWC loses less accuracy on E2, while the
AJ interval includes zero.
\clearpage
\section*{When Does a Single Lag Suffice?}
We vary the encoder and the search radius separately to see when
envelope alignment helps retrieval. For the fused model, the reference
and queries both pass through $A_0$. RPA, SAMGA, UBP and NICE omit
$A_0$ and therefore share the same EEG template and offsets. Within
each model we hold the encoder, prototype map and gallery fixed and
refit statistical STAGE for each condition.

\paragraph*{Retrieval model}
With integer offsets in $[-10,10]$, nine-output BWC exceeds lag by
0.700 Top-1 points on AJ and 3.150 on E2 with the fused model.
On the same 20 AJ participants, BWC exceeds lag by 9.025 points for RPA and 7.750
for SAMGA (Tables~\ref{tab:supp-native} and~\ref{tab:lag-tests}).
In two additional comparisons outside the six-test family below,
BWC gains 5.650 points over lag on UBP ($[3.675,7.700]$, 18/0/2)
and 3.850 on NICE ($[2.275,5.575]$, 18/1/1).
The four encoders use identical envelope offsets, yet each benefits
from a correction learned with its own frozen retrieval model.

\begin{figure}[h]
\centering
\includegraphics[width=\textwidth]{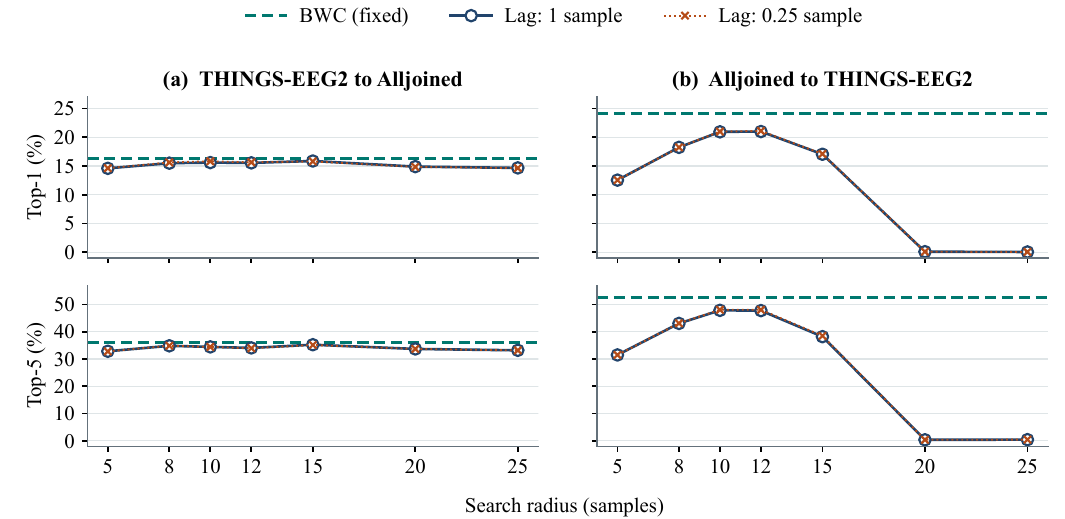}
\caption{Lag search on the original queries with the fused model.
At radius $r$, offsets range from $-r$ to $+r$ samples (4\,ms per
sample). The two step sizes yield nearly coincident curves. The dashed
line shows nine-output BWC with fixed bounds, independent of the search radius.}
\label{fig:lag-sensitivity}
\end{figure}

\paragraph*{Search range}
Widening the search from 10 to 25 samples costs 0.925 Top-1 points
on AJ (Fig.~\ref{fig:lag-sensitivity}(a)) but 20.900 on E2 (b).
On E2, nine of ten participants select a negative integer
offset at radius 10. All ten select $+20$ at radius 20 and offsets
from $+21$ to $+25$ at radius 25. Finer steps do not prevent the switch.
The narrow search constrains which envelope peaks can be matched.

\begin{table}[h]
\centering
\small
\caption{Paired Top-1 differences in percentage points. W/T/L counts
participants with positive, zero and negative differences. Radius
compares integer lag searches. Change compares the drop or gain from
the original queries to the mean of Table~\ref{tab:warp-results}
for BWC minus the corresponding change for lag.}
\label{tab:lag-tests}
\begin{tabular*}{\textwidth}{@{\extracolsep{\fill}}llrrrr@{}}
\toprule
Direction & Contrast & Difference & 95\% interval & W/T/L & Holm $p$\\
\midrule
E2 $\to$ AJ & RPA: BWC minus lag & $+9.025$ & $[4.825,13.950]$ & 19/0/1 & .000069\\
E2 $\to$ AJ & SAMGA: BWC minus lag & $+7.750$ & $[4.250,11.625]$ & 17/3/0 & .000076\\
\midrule
E2 $\to$ AJ & Fused: radius 25 minus 10 & $-0.925$ & $[-3.625,1.126]$ & 2/10/8 & 1.000\\
AJ $\to$ E2 & Fused: radius 25 minus 10 & $-20.900$ & $[-25.450,-15.600]$ & 0/0/10 & .007813\\
E2 $\to$ AJ & Fused: change, BWC minus lag & $-0.258$ & $[-1.000,0.538]$ & 8/0/12 & 1.000\\
AJ $\to$ E2 & Fused: change, BWC minus lag & $+0.631$ & $[-0.425,1.719]$ & 6/0/4 & .925781\\
\bottomrule
\end{tabular*}
\end{table}

We use two-sided exact paired sign flips across participants, with Holm
correction across the six contrasts. Pointwise percentile intervals
use 50,000 paired participant bootstrap draws (seed 8901) conditional
on the source fits.

\clearpage
\section*{Nonuniform Timing Perturbations}
Can a single shift compensate when different parts of a response move
in opposite directions? We apply three piecewise linear displacement
profiles to the fused model's input after $A_0$. Unlike the six
perturbations in Table~\ref{tab:supp-temporal-stress}, these profiles
lie outside the span of the affine and sinusoidal timing terms used
in source training.

\paragraph*{Sampling maps}
At output index $t=0,\ldots,174$ we sample the input at
$t+a\,d(t)$ by linear interpolation. Each batch uses one profile $d$
and one signed amplitude $a\in\{\pm2,\pm4,\pm6\}$ samples for all
channels and queries. We linearly interpolate $d$ between the knots
below. All 18 maps preserve both endpoints and increase strictly with $t$.

\begin{center}
\begin{tabular*}{\textwidth}{@{\extracolsep{\fill}}lll@{}}
\toprule
Profile & Sample indices & Displacement $d$ at the knots\\
\midrule
Stage & $(0,20,48,84,124,174)$ & $(0,1,1,-1,-1,0)$\\
Local & $(0,36,56,92,112,174)$ & $(0,0,-1,1,0,0)$\\
Asymmetric & $(0,32,46,132,174)$ & $(0,0,1,0,0)$\\
\bottomrule
\end{tabular*}
\end{center}

The stage profile moves two extended intervals in opposite directions.
The local profile reverses direction within a shorter window. The
asymmetric profile rises rapidly and returns gradually to zero.
The signs refer to sampling coordinates, not measured device delays.

\begin{table}[h]
\centering
\footnotesize
\newcommand{\WarpRows}{%
Stage & $-8$ & 8.225 & 24.050 & 15.125 & 34.100 & 15.875 & 35.575 & 10.450 & 30.900 & 20.350 & 47.900 & 21.850 & 52.850\\
 & $+8$ & 11.000 & 27.125 & 14.900 & 33.775 & 15.575 & 34.800 & 6.900 & 23.450 & 21.000 & 47.300 & 23.250 & 51.450\\
 & $-16$ & 6.875 & 20.350 & 14.050 & 33.750 & 14.375 & 33.975 & 11.600 & 32.750 & 15.550 & 38.500 & 20.500 & 50.750\\
 & $+16$ & 11.025 & 27.675 & 13.775 & 32.400 & 14.050 & 33.275 & 5.600 & 19.500 & 18.950 & 40.750 & 22.000 & 49.350\\
 & $-24$ & 5.025 & 16.175 & 12.150 & 30.400 & 12.000 & 31.000 & 11.250 & 34.100 & 5.050 & 16.150 & 17.600 & 45.200\\
 & $+24$ & 11.075 & 27.300 & 12.275 & 31.375 & 12.675 & 31.725 & 4.600 & 17.700 & 9.100 & 21.150 & 19.350 & 44.250\\
\midrule
Local & $-8$ & 10.725 & 26.350 & 15.475 & 34.600 & 16.050 & 35.725 & 8.050 & 26.200 & 20.550 & 47.200 & 23.000 & 52.450\\
 & $+8$ & 9.925 & 25.125 & 15.325 & 34.050 & 15.925 & 36.075 & 8.800 & 27.750 & 21.150 & 48.400 & 23.850 & 52.900\\
 & $-16$ & 10.675 & 26.300 & 14.400 & 32.950 & 15.175 & 34.200 & 7.400 & 25.300 & 19.650 & 46.700 & 21.750 & 51.800\\
 & $+16$ & 9.000 & 23.550 & 14.425 & 32.300 & 14.550 & 34.850 & 9.350 & 28.450 & 20.800 & 47.950 & 23.400 & 53.000\\
 & $-24$ & 10.450 & 25.950 & 13.825 & 31.925 & 14.300 & 32.350 & 6.800 & 23.950 & 18.900 & 45.050 & 20.100 & 49.550\\
 & $+24$ & 7.925 & 22.025 & 12.775 & 31.225 & 13.475 & 32.975 & 9.750 & 29.000 & 19.750 & 48.150 & 22.600 & 52.900\\
\midrule
Asymmetric & $-8$ & 8.875 & 23.675 & 15.100 & 33.850 & 15.600 & 35.675 & 10.050 & 31.300 & 21.650 & 48.850 & 24.050 & 53.700\\
 & $+8$ & 11.200 & 27.800 & 15.600 & 34.275 & 16.300 & 36.025 & 7.600 & 23.800 & 19.650 & 46.350 & 22.800 & 51.300\\
 & $-16$ & 7.500 & 21.100 & 14.575 & 33.125 & 14.550 & 34.525 & 12.150 & 34.650 & 22.050 & 49.900 & 24.050 & 53.900\\
 & $+16$ & 11.875 & 28.975 & 15.050 & 33.375 & 15.500 & 34.450 & 6.300 & 22.000 & 18.650 & 44.750 & 21.250 & 50.100\\
 & $-24$ & 6.375 & 18.300 & 13.000 & 31.100 & 13.625 & 32.525 & 14.150 & 37.750 & 20.300 & 46.750 & 24.200 & 53.150\\
 & $+24$ & 12.275 & 30.050 & 14.350 & 32.050 & 14.525 & 33.000 & 5.150 & 19.200 & 14.100 & 34.250 & 19.650 & 47.550\\
\midrule
Mean &  & 9.446 & 24.549 & 14.232 & 32.813 & 14.674 & 34.040 & 8.664 & 27.097 & 18.178 & 42.558 & 21.958 & 50.897\\
}
\renewcommand{\arraystretch}{1.22}
\setlength{\tabcolsep}{1.5pt}
\caption{Retrieval accuracy (\%) under all 18 perturbations. The second
column gives the signed amplitude in milliseconds. None leaves the
perturbed batch unchanged; Lag searches integer offsets in $[-10,10]$;
BWC predicts one correction from the same batch. Each condition uses
statistical STAGE. We average equally over perturbations within each
participant, then over the 20 AJ or 10 E2 participants.}
\label{tab:warp-results}
\begin{tabular*}{\textwidth}{@{\extracolsep{\fill}}lr*{12}{r}@{}}
\toprule
& & \multicolumn{6}{c}{E2 $\to$ AJ} & \multicolumn{6}{c}{AJ $\to$ E2}\\
\cmidrule(lr){3-8}\cmidrule(lr){9-14}
& & \multicolumn{2}{c}{None} & \multicolumn{2}{c}{Lag} & \multicolumn{2}{c}{BWC}
  & \multicolumn{2}{c}{None} & \multicolumn{2}{c}{Lag} & \multicolumn{2}{c}{BWC}\\
\cmidrule(lr){3-4}\cmidrule(lr){5-6}\cmidrule(lr){7-8}\cmidrule(lr){9-10}\cmidrule(lr){11-12}\cmidrule(lr){13-14}
Profile & ms & Top-1 & Top-5 & Top-1 & Top-5 & Top-1 & Top-5
             & Top-1 & Top-5 & Top-1 & Top-5 & Top-1 & Top-5\\
\midrule
\WarpRows
\bottomrule
\end{tabular*}
\end{table}

\paragraph*{Dependence on the displacement profile}
On AJ~$\to$~E2, BWC averages 20.758\% Top-1 across the six stage
perturbations, compared with 15.000\% for lag. The gap narrows
for the local (22.450\% versus 20.133\%) and asymmetric profiles
(22.667\% versus 19.400\%). Across all 18 perturbations, BWC loses
0.631 points less than lag on E2 and 0.258 points more on AJ relative
to each method's original accuracy. Neither difference in change is
significant after Holm correction (Table~\ref{tab:lag-tests}).
Much of BWC's lead under these warps therefore reflects its higher
accuracy on the original queries. The two methods incur similar
average losses relative to their respective starting points.
\clearpage
\section*{Category Ranking with Visually Similar Distractors}
\paragraph*{EEG and image similarity}
The traces in Fig.~1(a,b) show Oz after per-record alignment $A_0$ and
before batch correction, using the same E2-trained model. Time is on the
250~Hz model grid. For the image in (a), we average the responses of
10 E2 and 20 AJ participants separately. The positive maxima occur at
232 and 284~ms, respectively, on the aligned grid for this image.

In Fig.~1(b) we ask whether a candidate that shares a THINGS category
with the viewed image outranks one that shares none. We compare pairs in
the original 200-way rankings, excluding the exact match and images
without category labels. Each original color photograph appears beside
its local luminance contrast map. For the grayscale version $I$ of each
photograph resized to $64\times64$, we
compute $G_2 * |G_1 * I-G_4 * I|$, where $G_s$ is a Gaussian kernel with
standard deviation $s$ pixels. Similarity is the Pearson correlation
between flattened maps. For display, we scale each map to its own range.

\paragraph*{The drum example}
We selected the example in Fig.~1(b) post hoc from AJ participant 12
to illustrate a ranking reversal in which MontageBridge places the
target first and a related image in the top five. The drum and chimes
share the THINGS category \emph{musical instrument}. The birthday cake
shares no category with the drum, but both have a bright circular rim
near the top of the image. In order of increasing contrast correlation
with the drum, the ferry ($r=-.440$), chimes ($r=.117$) and cake
($r=.388$) occupy positions 1, 141 and 187 among 193 annotated
alternatives. ``Middle'' combines the two middle bins in Fig.~1(d).

The Oz traces share an amplitude scale. Pearson correlations with the
drum's Oz response across all 175 samples (0--696~ms) are $.895$,
$.944$ and $.907$, respectively. Of the three alternatives, the chimes
have the highest waveform correlation and the cake the highest contrast
correlation. The arrows under ``Closest match'' identify these two
neighbors. The ``Rank'' row gives full-gallery ranks from statistical STAGE
to MontageBridge: drum $2\to1$, ferry $111\to54$, chimes $22\to4$
and cake $5\to59$. Only the drum is the correct retrieval target.
The Oz correlations compare separate recordings from the same participant
for illustration. Both decoders rank image prototypes using the 17-channel
query EEG.

\paragraph*{Category wins across contrast bins}
For each of the 194 annotated images, we order the other 193 by similarity.
We split this list into four bins of 48, 48, 49 and 48 images. For every
related candidate among the middle 97, we compute its win rate against
unrelated distractors in each bin, counting ties as half wins. We average
pairs within each of the 190 eligible queries, then weight queries and
participants equally. The inset in Fig.~1(d) pools all 30 participants
(vertical range: 54.5--60.0\%). From low to high similarity, win rates
are 57.64, 56.16, 56.03 and 55.46\% for SCORE; 57.83, 56.54, 56.32 and
55.74\% for statistical STAGE; and 59.44, 58.10, 57.78 and 57.02\% for
MontageBridge. Shading marks the gap between MontageBridge and STAGE.
The two middle bins are descriptive. The table compares the outer bins
separately for each transfer direction.

\begin{center}\small
\begin{tabular*}{\textwidth}{@{\extracolsep{\fill}}llrrrc@{}}
\toprule
Transfer & Matcher & Low (\%) & High (\%) & High minus low (pp) [95\% CI] & $p_{\rm Holm}$\\
\midrule
E2 $\to$ AJ & Prototype cosine & 53.27 & 54.06 & $+0.79\;[-0.42,2.01]$ & .225\\
& SCORE & 57.42 & 55.33 & $-2.10\;[-2.52,-1.67]$ & $<.001$\\
& Statistical STAGE & 57.79 & 55.80 & $-1.98\;[-2.48,-1.50]$ & $<.001$\\
& BWC & 59.12 & 56.73 & $-2.39\;[-2.85,-1.93]$ & $<.001$\\
\midrule
AJ $\to$ E2 & Prototype cosine & 56.23 & 53.43 & $-2.80\;[-3.73,-1.66]$ & .0098\\
& SCORE & 58.08 & 55.72 & $-2.35\;[-2.60,-2.10]$ & .0098\\
& Statistical STAGE & 57.93 & 55.61 & $-2.31\;[-2.62,-1.97]$ & .0098\\
& BWC & 60.08 & 57.60 & $-2.48\;[-2.74,-2.21]$ & .0098\\
\bottomrule
\end{tabular*}
\end{center}

This comparison uses two-sided exact paired sign flips over
participants (20 AJ, 10 E2), with Holm correction across the eight rows.
Pointwise intervals use 50,000 paired participant bootstrap draws
(seed 69018) conditional on the source fit and gallery.
Even in the highest similarity bin, BWC raises the win rate over
statistical STAGE by 0.924 points on AJ and 1.984 on E2. Its advantage
is larger in the lowest bin: across the two extremes, the win rate
falls by 2.39 and 2.48 points with BWC versus 1.98 and 2.31 with STAGE.
Thus BWC raises category win rates at both extremes, while the decline
with increasing contrast similarity remains. The bins also vary in
shape, texture and color.

\paragraph*{Separating category and contrast}
Figure~5 compares two ranking preferences over 189 eligible queries.
For \emph{Category}, we compare related and unrelated candidates within
the same contrast-similarity decile. For \emph{Contrast}, we compare
candidates in the upper and lower halves of contrast similarity while
holding their category relation to the stimulus fixed. We measure both
changes relative to statistical STAGE for each participant.
BWC raises Category by 1.147 and 2.268 points, compared with 0.261
and 0.061 for Contrast. The paired differences are 0.886 points
($[0.459,1.371]$) and 2.207 ($[1.190,3.318]$), respectively.
We adjust the two-sided sign-flip tests for the difference across
four comparisons per direction: statistical STAGE, constant correction,
no batch timing and no $\mathcal L_{\rm retain}$. The corresponding
Holm $p$-values are .002, .008, .008 and .654 on AJ and .029, .029,
.029 and .855 on E2.
Even among candidates with similar local contrast, BWC favors images
related to the stimulus. This preference is stronger with adaptive
timing than without the batch warp, whereas omitting the retention
loss changes it little.
\clearpage
\section*{How Does One Correction Affect Different Stimuli?}
\begin{figure}[!ht]
\centering
\includegraphics[width=\textwidth]{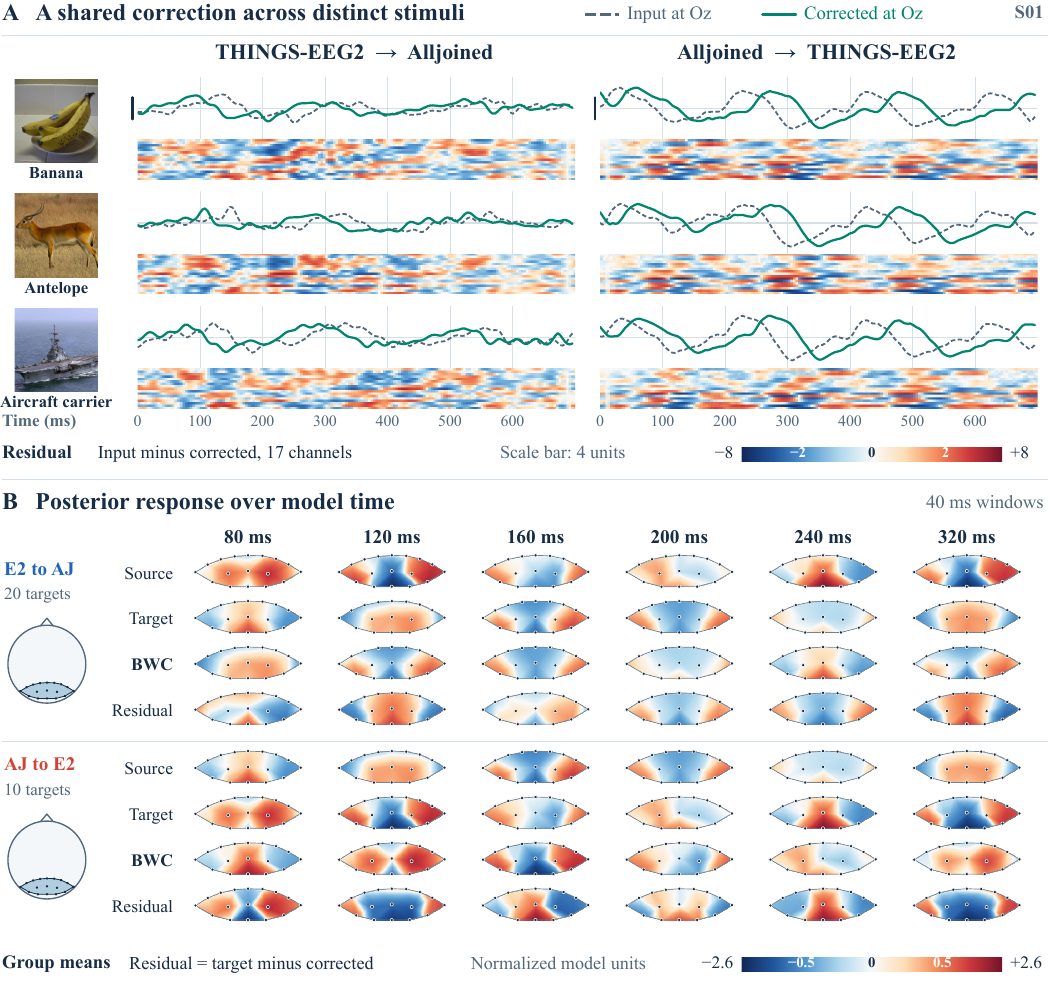}
\caption{Waveform correction on the model time grid.
(A) Participant 01 in each target dataset, with the first eligible image
of each category in gallery order. Traces show unsmoothed Oz after $A_0$
and after BWC. Strips show input minus output from P7 to O2 in the order
of the encoder inputs. (B) Means over 200 stimuli, then participants.
Each map averages ten samples at 250\,Hz, interpolating inside the
17-electrode patch shown at left (nose up). Both directions share an
asinh color scale within each panel (linear widths 0.7 in A, 0.15 in B).
Source test EEG serves as a reference after inference.}
\label{fig:atlas-wave}
\end{figure}

BWC shares a sampling offset $\Delta(t)=\psi_c(t)-t$ across 200
responses. Before spatial mixing, the input-minus-output residual
for a small offset on a locally smooth trace is
$u_i(t)-u_i(t+\Delta(t))\approx-\Delta(t)u_i'(t)$.
The same offset can therefore produce opposite changes on rising
and falling slopes. Figure~\ref{fig:atlas-wave} shows individual
responses (A) and their average over stimuli and participants (B).

For each participant we compare all 19,900 cosine distances between
flattened $17\times175$ records before and after BWC. Mean Spearman
correlations of .98962 on AJ and .99682 on E2 show that the ordering
of waveform distances changes little despite the stimulus-specific
residuals. We next examine which distinctions survive encoding.

\clearpage
\section*{Do Responses Move Toward Their Category?}
We examine the frozen encoder before statistical STAGE. Of 200 images,
96 belong to exactly one of three THINGS categories: food, animal and
vehicle. For each transfer direction, we project onto the plane through
the three source EEG category centers. We use the same coordinates
before and after BWC. Labels and source test EEG enter this analysis
only after adaptation.

\begin{figure}[!ht]
\centering
\includegraphics[width=\textwidth]{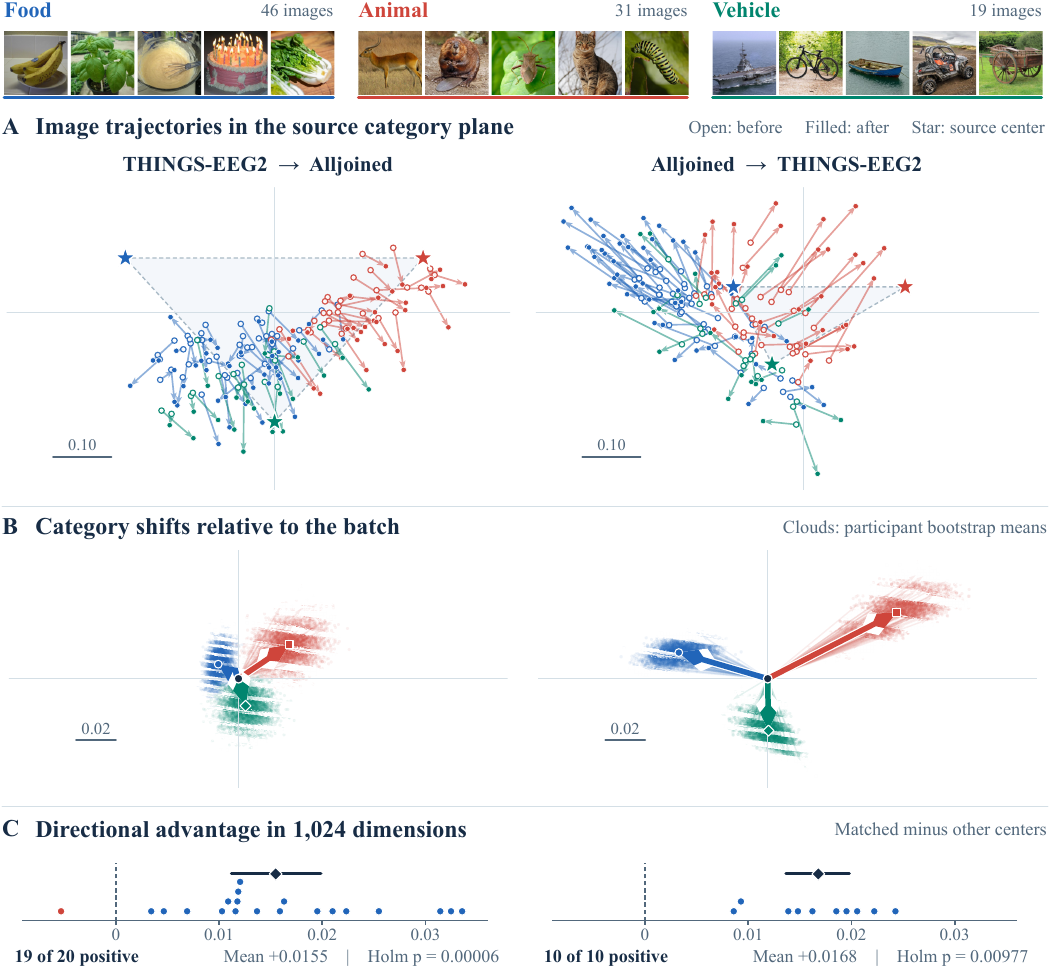}
\caption{Category structure of the displacement. The strip shows the first
five eligible images per category. (A) Each arrow joins the mean target
embedding for one image before and after BWC. Stars mark source category
centers. (B) For each participant we subtract the mean displacement over
all 200 images from each category's mean displacement. Arrows start at
zero; clouds show 5,000 bootstrap means from resampling participants
jointly across categories. Axes have the same scale across directions
within each row. (C) Each dot represents one participant in the full
embedding space. Diamonds and bars show means and pointwise 95\%
bootstrap intervals. Table~\ref{tab:atlas-tests} gives the paired tests.}
\label{fig:atlas-flow}
\end{figure}

Individual trajectories vary (Fig.~\ref{fig:atlas-flow}(A)), yet
category means diverge after subtracting the shared displacement (B).
In the full space (C), we compare the cosine of each displacement
toward its source category center with the mean cosine toward the other
two. We exclude the same image from its center and weight categories
equally. The matching category has an advantage for 19 of 20 AJ
participants and all ten E2 participants.

\clearpage
\section*{Dataset Preference and Category Ranking}
For the same stimulus, how often is another participant from the same
dataset closer in EEG cosine similarity than one from the other dataset?
We exclude self-comparisons and weight the datasets equally. For category
ranking, we hold the participant fixed and ask how often a related image
outranks an unrelated one, excluding the stimulus itself. We give ties
half credit and weight the 194 eligible queries equally.

\begin{figure}[!ht]
\centering
\includegraphics[width=\textwidth]{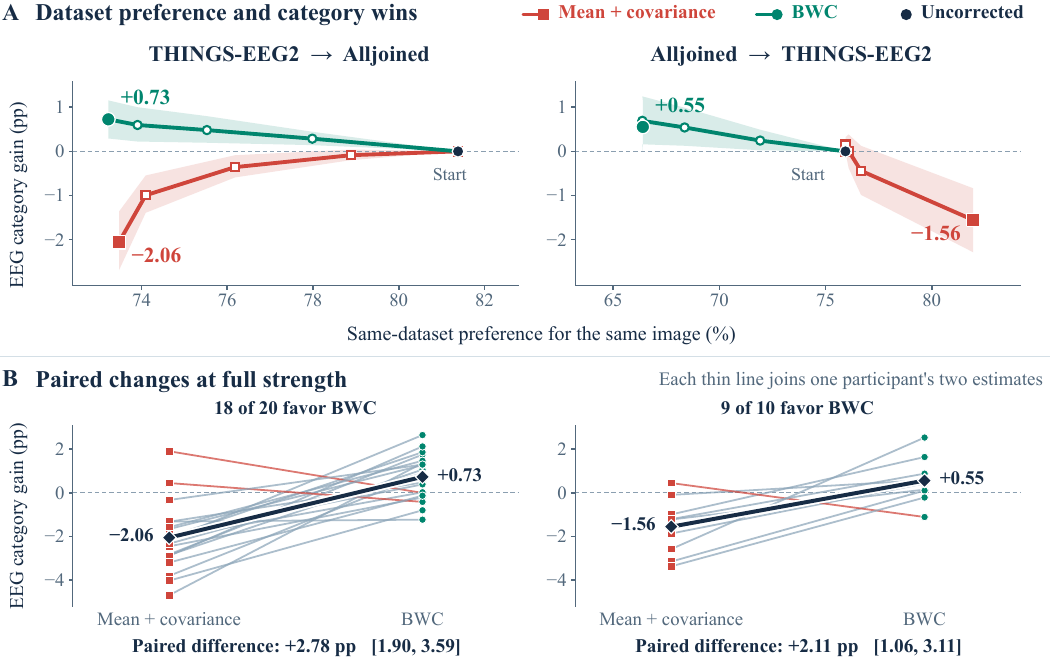}
\caption{Before statistical STAGE. (A) From the uncorrected input, we
scale the BWC coefficients or interpolate toward mean and covariance
alignment in feature space, renormalizing the embeddings. Points denote
0, 25, 50, 75 and 100\% of each path. Left indicates less preference for
the same dataset; up indicates more same-category wins within EEG.
Shading gives pointwise 95\% intervals on the vertical axis.
(B) Thick lines connect cohort means. Red lines identify participants
with higher gains under feature alignment. Intervals use 5,000 paired
participant bootstrap draws. The feature control uses source training
statistics and is distinct from SCORE and STAGE.}
\label{fig:atlas-preference}
\end{figure}

BWC reduces same-dataset preference from 81.38\% to 73.23\% on AJ and
from 75.94\% to 66.39\% on E2 (Fig.~\ref{fig:atlas-preference}(A)).
The feature alignment path instead increases this preference on E2.
Within EEG, category wins rise by .73 and .55 points with BWC and fall
by 2.06 and 1.56 with feature alignment (B). Against prototypes,
category ranking improves even as both global RDM change intervals
span zero (Table~\ref{tab:atlas-tests}).

\begin{table}[!ht]
\centering\small
\caption{Full-dimensional paired contrasts. Category measures wins against
unrelated prototypes (percentage points). Distance is the mean distance
to other centers minus distance to the matching center. RDM is the
EEG--prototype Spearman correlation. These rows compare BWC with
uncorrected input; Direction compares matching and other centers
(Fig.~\ref{fig:atlas-flow}(C)). Intervals use 50,000 participant bootstrap
draws conditional on the frozen models, source references and gallery.
We apply Holm correction to eight two-sided exact participant sign-flip
tests.}
\label{tab:atlas-tests}
\begin{tabular*}{\textwidth}{@{\extracolsep{\fill}}lrrrr@{}}
\toprule
&\multicolumn{2}{c}{E2 $\to$ AJ ($n=20$)}&\multicolumn{2}{c}{AJ $\to$ E2 ($n=10$)}\\
\cmidrule(lr){2-3}\cmidrule(lr){4-5}
Contrast & Mean [95\% interval] & Holm $p$ & Mean [95\% interval] & Holm $p$\\
\midrule
Category & $+1.471\ [0.860,2.159]$ & .000147 & $+2.064\ [1.147,2.919]$ & .017578\\
Direction & $+0.01549\ [0.01119,0.01987]$ & .000061 & $+0.01679\ [0.01365,0.01979]$ & .009766\\
Distance & $+0.00626\ [0.00359,0.00905]$ & .000710 & $+0.01059\ [0.00652,0.01428]$ & .015625\\
RDM & $+0.01030\ [-0.00297,0.02416]$ & .324638 & $-0.00571\ [-0.02638,0.01233]$ & .625000\\
\bottomrule
\end{tabular*}
\end{table}
\clearpage
\section*{Which Images Enter the Top Five?}
For the second stimulus in Fig.~\ref{fig:atlas-wave}(A), the correct image
rises from rank 20 to 2 on Alljoined but falls from 6 to 26 on THINGS-EEG2.

\begin{figure}[!ht]
\centering
\includegraphics[width=.97\textwidth]{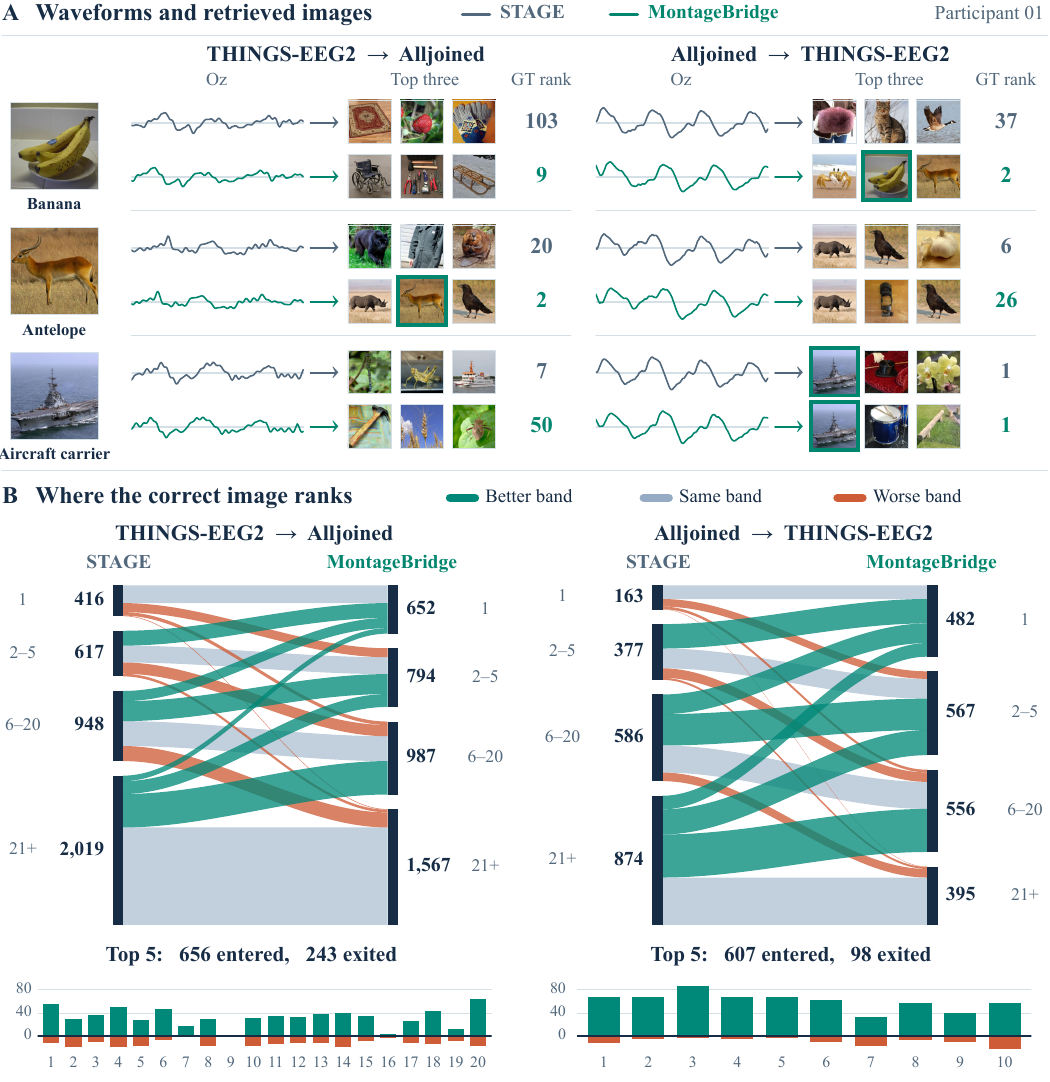}
\caption{Paired retrieval outcomes with the nine-coefficient BWC. (A) Each pair shows Oz before and after BWC
on the same model time grid as Fig.~\ref{fig:atlas-wave}, the top three retrieved
images and the rank of the viewed image among 200 candidates. Both models
use all 17 channels. (B) Ribbon widths give the fraction of participant-query
pairs moving between rank bands. Counts beside each band sum to 4,000 on
Alljoined and 2,000 on THINGS-EEG2 per method. Bars show entries above zero
and exits below zero for each participant, indexed by ID.}
\label{fig:atlas-retrieval}
\end{figure}

The same stimulus can gain rank in one direction and lose it in the other
(Fig.~\ref{fig:atlas-retrieval}(A)). Across all images, 656 entries and
243 exits yield 413 additional Top-5 hits on AJ. On E2, 607 entries and
98 exits yield 509 additional hits (Fig.~\ref{fig:atlas-retrieval}(B)).
Entries outnumber exits for 19 of 20 and all ten participants, respectively.
\clearpage
\section*{What Remains After a Constant Shift?}
Each participant contributes one nine-dimensional vector estimated from
200 unlabeled queries. To isolate the time-varying part of the sampling
rule, we subtract the constant that best fits each participant's offsets
in squared error: their mean over all 175 samples.

\begin{figure}[!ht]
\centering
\includegraphics[width=.97\textwidth]{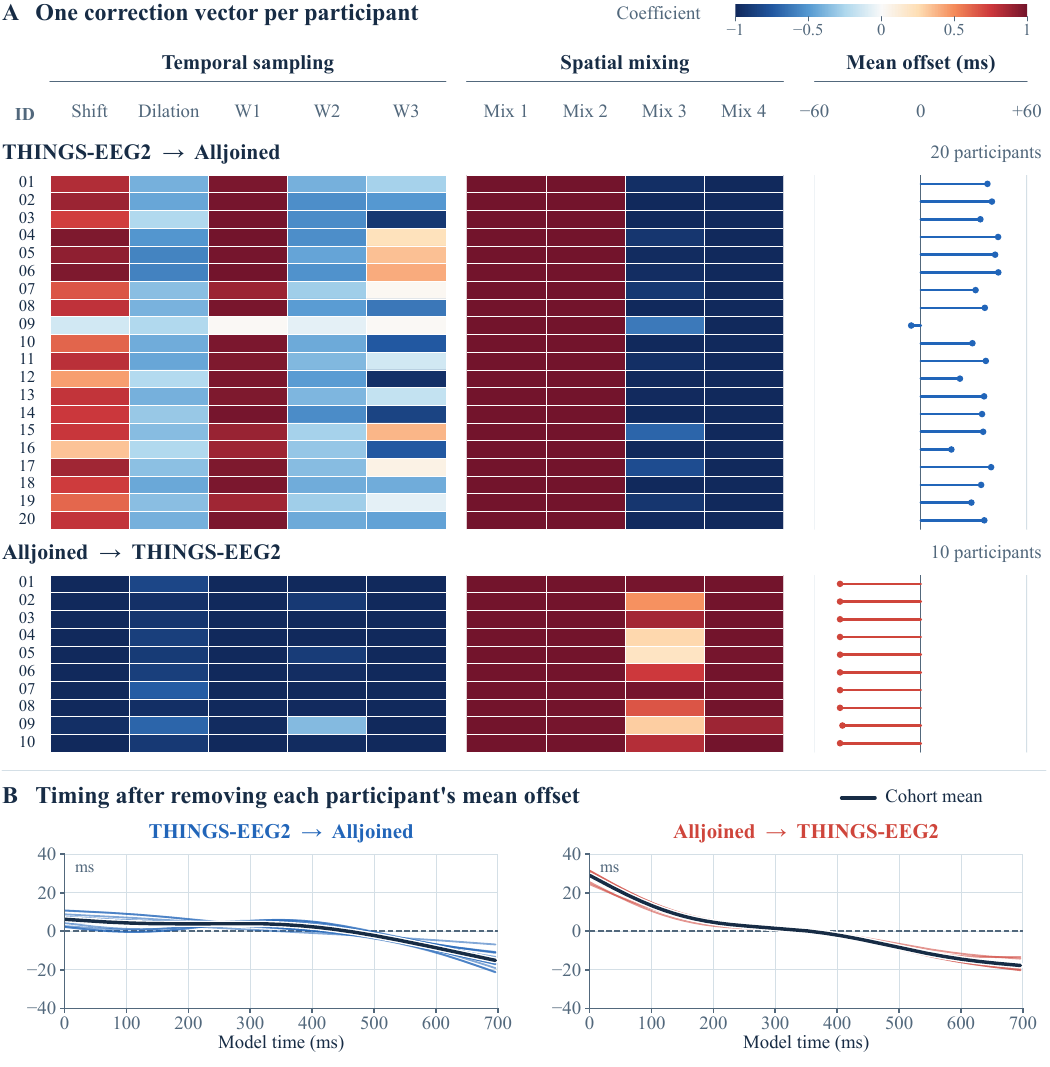}
\caption{Individual correction profiles. (A) Each row gives the bounded
coefficients before scaling. W1--W3 control local timing.
Mix 1--4 weight the four fixed spatial basis pairs. The right column shows
the mean input-minus-output sampling offset before boundary reflection.
(B) Thin lines show individual offsets after subtracting that mean.
The two directions use separately trained estimators.}
\label{fig:atlas-codes}
\end{figure}

Mean offsets are positive for 19 of 20 AJ participants and negative
for all ten E2 participants (Fig.~\ref{fig:atlas-codes}(A)). Removing
these offsets reveals a time-varying displacement (B), with median
RMS values of 6.30 and 12.12\,ms. A constant lag preserves peak
spacing and cannot reproduce this variation.

\clearpage
\section*{Which Operations Change the Waveform?}
We hold each participant's code fixed and evaluate four nested corrections
on the same input. Starting with translation, we add dilation, then local
warping, then spatial mixing. At fixed code the operator is linear in the input,
so we can apply it to each participant's mean over the 200 stimuli.

\begin{figure}[!ht]
\centering
\includegraphics[width=.97\textwidth]{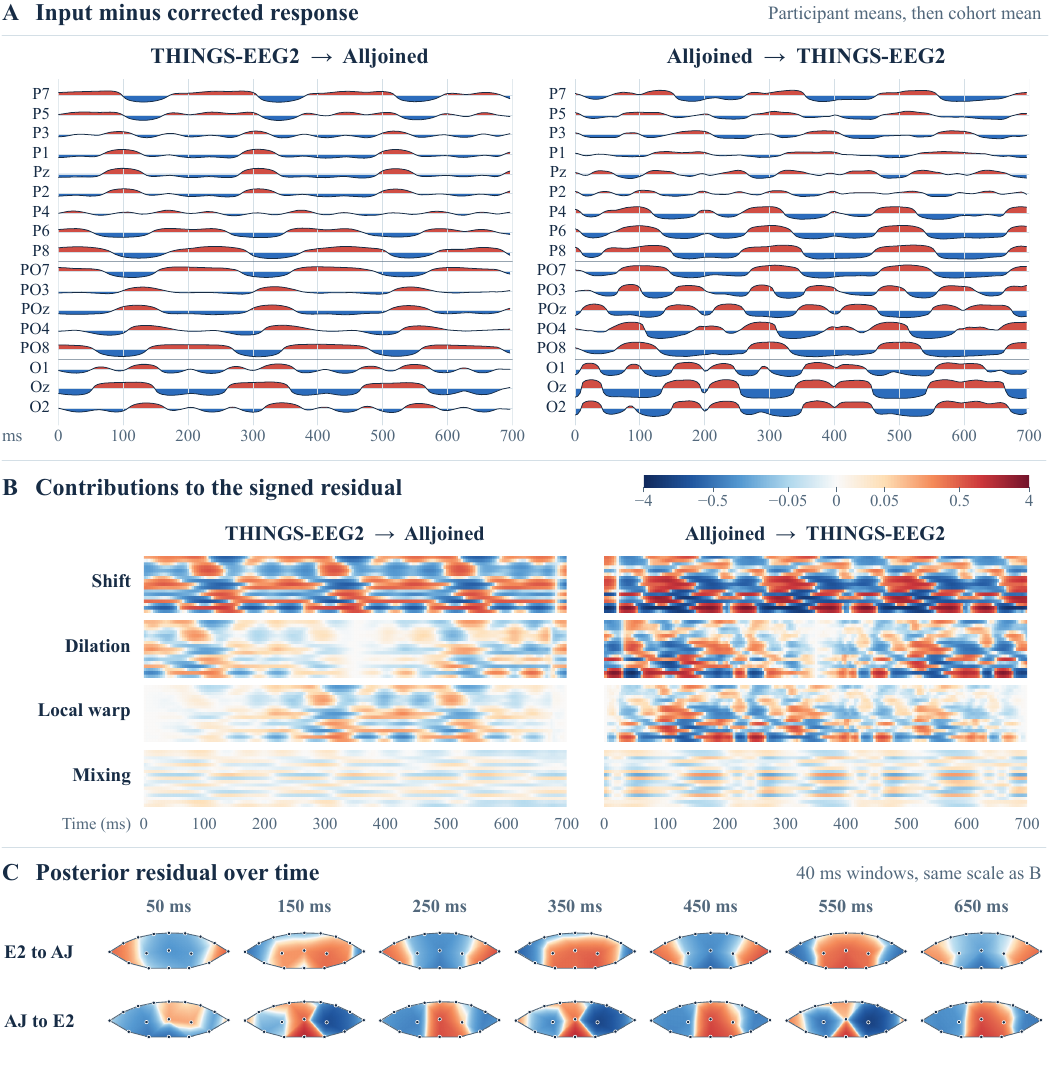}
\caption{Decomposition of the mean response in normalized model units.
(A) Red and blue indicate positive and negative input-minus-output
residuals (asinh scale, linear width 0.12). (B) Each strip subtracts the
next output from the preceding one, starting with the input. Rows follow
the channel order in A. The four signed terms sum to A before display
scaling. (C) Mean residuals in 40\,ms windows centered at the indicated
times, interpolated within the 17 posterior electrodes. B and C share
an asinh scale with linear width 0.025.}
\label{fig:atlas-components}
\end{figure}

Figure~\ref{fig:atlas-components}(A) decomposes into four successive
changes (B), each with a distinct spatial pattern (C). In this order,
translation produces the largest median RMS change (.618 and 1.163),
followed by dilation (.135 and .530), local warping (.129 and .285)
and mixing (.042 and .053). Table~\ref{tab:supp-input-controls}
tests the effect of mixing on retrieval at fixed sampling coordinates.
\clearpage
\section*{How Do Responses to the Same Image Vary Across Datasets?}
We examine the frozen encoder's global branch before statistical STAGE.
Unlike the category plane in Fig.~\ref{fig:atlas-flow}, the axes here use
no category labels. For each direction, we average unit EEG embeddings
over source participants for each image and fit PCA to the 200 means.
We keep the source origin and axes fixed for both target conditions.

\begin{figure}[!ht]
\centering
\includegraphics[width=.96\textwidth]{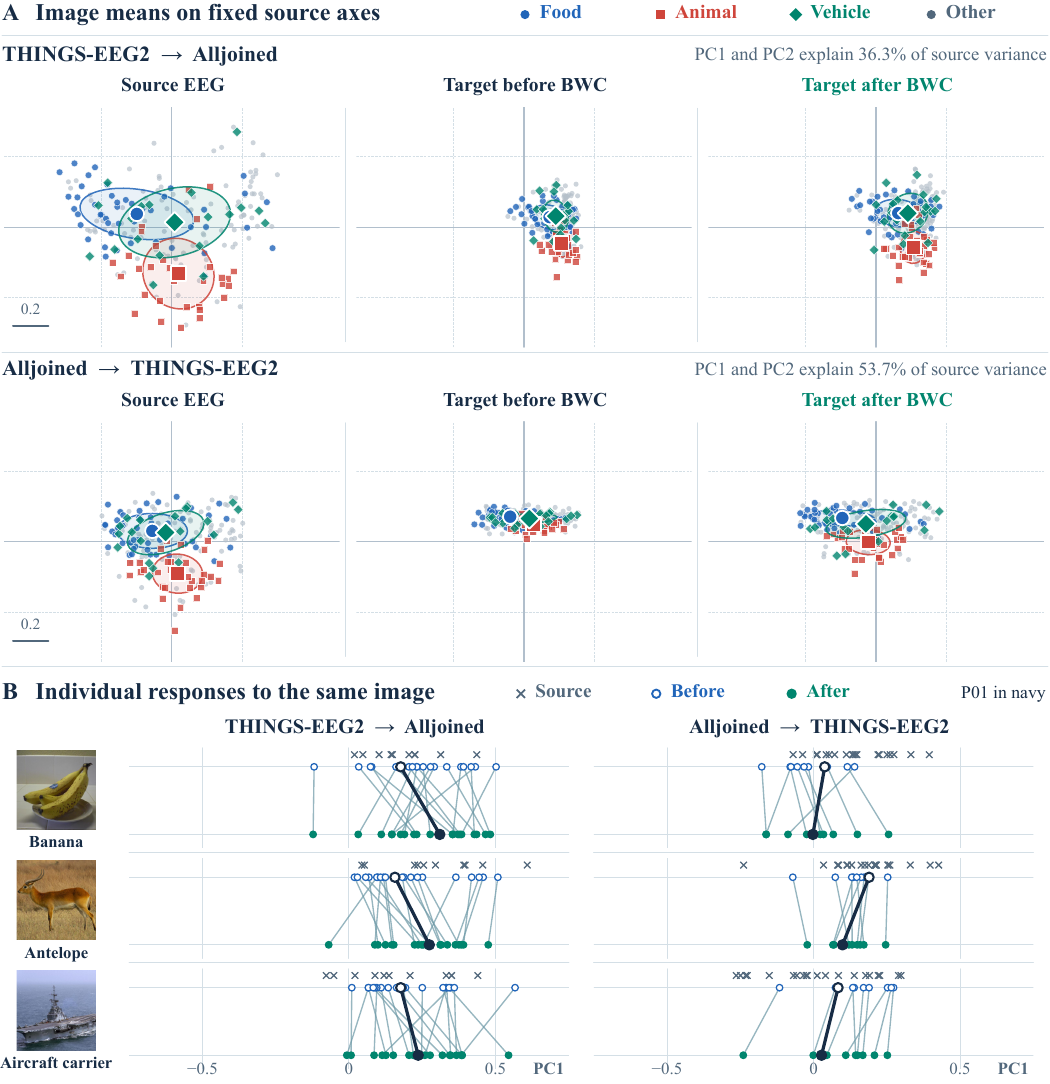}
\caption{EEG responses on source principal components.
(A) Each point is one image mean (PC1 horizontal, PC2 vertical).
Colors highlight the 96 images from Fig.~\ref{fig:atlas-flow}; the
remaining 104 are gray. Large symbols mark category means. Ellipses
show one standard deviation along each principal axis of a category.
(B) For the three images in Fig.~\ref{fig:atlas-wave}, crosses show
source participants' PC1 scores. Each line connects one target
participant before and after BWC. Navy highlights participant 01 in
each target cohort. Source and target participants are distinct.}
\label{fig:atlas-geometry}
\end{figure}

Target image means cluster more tightly than source means in
Fig.~\ref{fig:atlas-geometry}(A). Panel (B) separates the individual
responses behind each mean. The axes capture 36.3\% and 53.7\% of
source variation, so we test image ordering in all 1,024 dimensions.

\clearpage
\section*{Can EEG Distinguish Images Within a Category?}
Given a target participant's EEG, does a source participant's response
to the same image outrank their response to a different, related image?
If we exclude the viewed image, does a related image outrank an unrelated
one? We compare EEG embeddings by cosine similarity. Source test EEG
and category labels enter only after inference.

\begin{figure}[!ht]
\centering
\includegraphics[width=.97\textwidth]{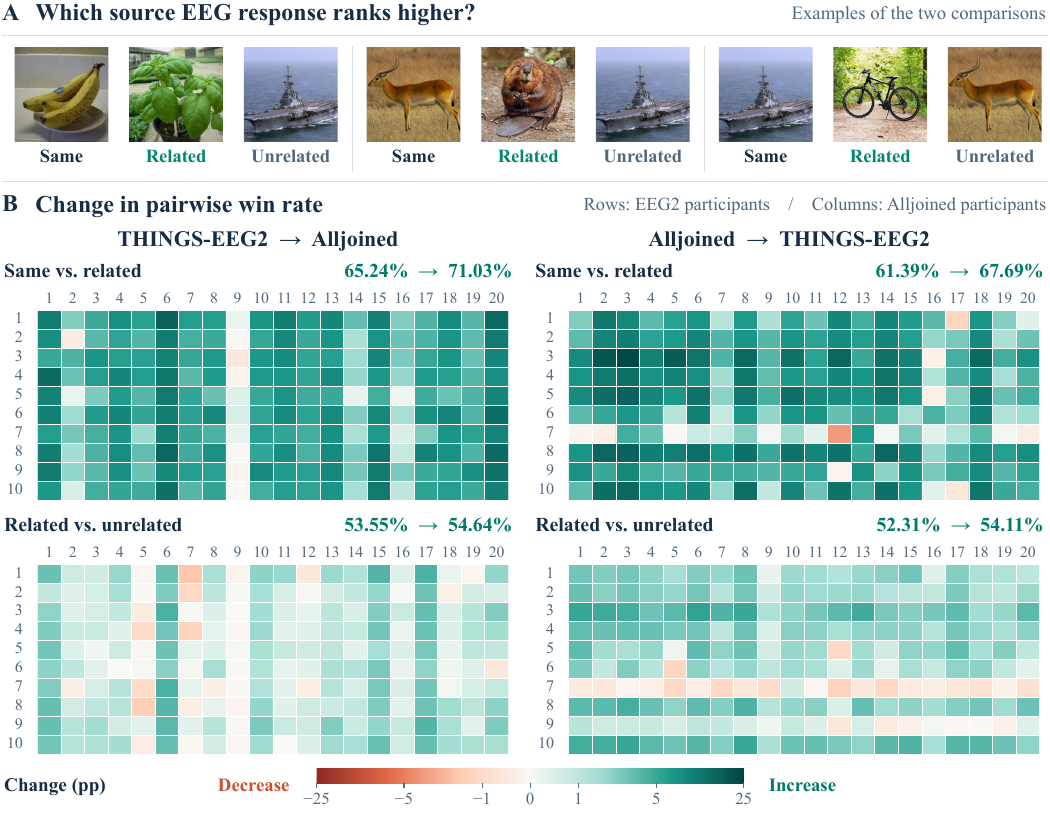}
\caption{Cross-dataset EEG comparisons before and after BWC.
(A) Each triplet shows the viewed image and the first eligible alternatives
in gallery order. Related images share at least one THINGS category with
the viewed image; unrelated images have annotations but share none.
(B) Each cell shows the change for one participant pair (teal: increase;
orange: decrease; asinh scale, linear width 1 percentage point).
We compute all $200\times200$ similarities per pair, compare all eligible
alternatives, give ties half credit and weight the 194 eligible queries
equally. Percentages above each matrix are mean win rates.}
\label{fig:atlas-pairs}
\end{figure}

\begin{table}[!ht]
\centering\small
\caption{Paired changes in EEG win rate (percentage points). We average
over source participants within each target participant. Improved counts
target participants with positive changes. Pointwise 95\% intervals use
50,000 target bootstrap draws conditional on the source cohort, frozen
models and gallery. We apply Holm correction to the four
two-sided exact sign-flip tests over target participants.}
\label{tab:atlas-geometry}
\begin{tabular*}{\textwidth}{@{\extracolsep{\fill}}llrrr@{}}
\toprule
Transfer & Comparison & Mean [95\% interval] & Improved & Holm $p$\\
\midrule
E2 $\to$ AJ & Same vs.\ related & $+5.784\ [4.490,7.097]$ & 20/20 & .0000076\\
 & Related vs.\ unrelated & $+1.094\ [0.665,1.561]$ & 17/20 & .0001431\\
\midrule
AJ $\to$ E2 & Same vs.\ related & $+6.300\ [4.733,7.782]$ & 10/10 & .0039063\\
 & Related vs.\ unrelated & $+1.805\ [1.064,2.492]$ & 9/10 & .0058594\\
\bottomrule
\end{tabular*}
\end{table}

In the finer comparison in Fig.~\ref{fig:atlas-pairs}(A), both
candidates share a category with the stimulus. After averaging over
source participants in (B), all 30 target participants rank the
identical image above a related one more often with BWC, with mean
gains of 5.784 points on AJ and 6.300 on E2 (Table~\ref{tab:atlas-geometry}).
The improvement in category ranking thus extends to distinguishing
individual images within a category, even before STAGE.

\end{document}